\documentclass[10pt,twocolumn,letterpaper]{article}
\usepackage[pagenumbers]{cvpr}
\usepackage{multirow}

\definecolor{cvprblue}{rgb}{0.21,0.49,0.74}
\usepackage[pagebackref,breaklinks,colorlinks,allcolors=cvprblue]{hyperref}
\hypersetup{
    pdftitle={DefO-Flow: Monocular 4D Garment Reconstruction with Shape and Deformation Flows},
    pdfauthor={Yingxuan You, Lilian Welschinger, Ren Li, Federico Stella, Oliver Heinimann, Pascal Fua},
    pdfsubject={Monocular 4D garment reconstruction},
    pdfkeywords={garment reconstruction, flow matching, monocular video, 4D reconstruction}
}

\newcommand{\parag}[1]{\vspace{-2mm}\paragraph{#1}}
\newcommand{\ours}{{\itshape DefO-Flow}\xspace}
\newcommand{\defo}{{\itshape DefO-Voxel}\xspace}
\newcommand{\defg}{{\itshape DefO-Garment}\xspace}

\renewenvironment{abstract}{%
    \par\centerline{\large\bfseries\abstractname}%
    \vspace{6pt}\noindent\itshape\ignorespaces
}{%
    \par\vspace{6pt}%
}

\makeatletter
\patchcmd{\@maketitle}{\vskip .375in}{\vskip .125in}{}{}
\patchcmd{\@maketitle}{\vspace*{12pt}}{\vspace*{0pt}}{}{}
\patchcmd{\@maketitle}{\vspace*{24pt}}{\vspace*{12pt}}{}{}
\makeatother

\title{DefO-Flow: Monocular 4D Garment Reconstruction with Shape and Deformation Flows}
\author{%
    Yingxuan You\textsuperscript{1}\hspace{0.75em}%
    Lilian Welschinger\textsuperscript{1}\hspace{0.75em}%
    Ren Li\textsuperscript{2}\hspace{0.75em}%
    Federico Stella\textsuperscript{1}\hspace{0.75em}%
    Oliver Heinimann\textsuperscript{1}\thanks{Equal supervision.}\hspace{0.75em}%
    Pascal Fua\textsuperscript{1}\footnotemark[1]\\
    \textsuperscript{1}EPFL\qquad
    \textsuperscript{2}Southern University of Science and Technology\\
    {\ttfamily\small \{name.surname\}@epfl.ch\qquad liren@sustech.edu.cn}
}

\begin{document}

\makeatletter
\g@addto@macro\@maketitle{%
   \vspace{-2mm}
    \noindent\begin{minipage}{\textwidth}
        \centering
        \captionsetup{type=figure}
        \includegraphics[width=\linewidth]{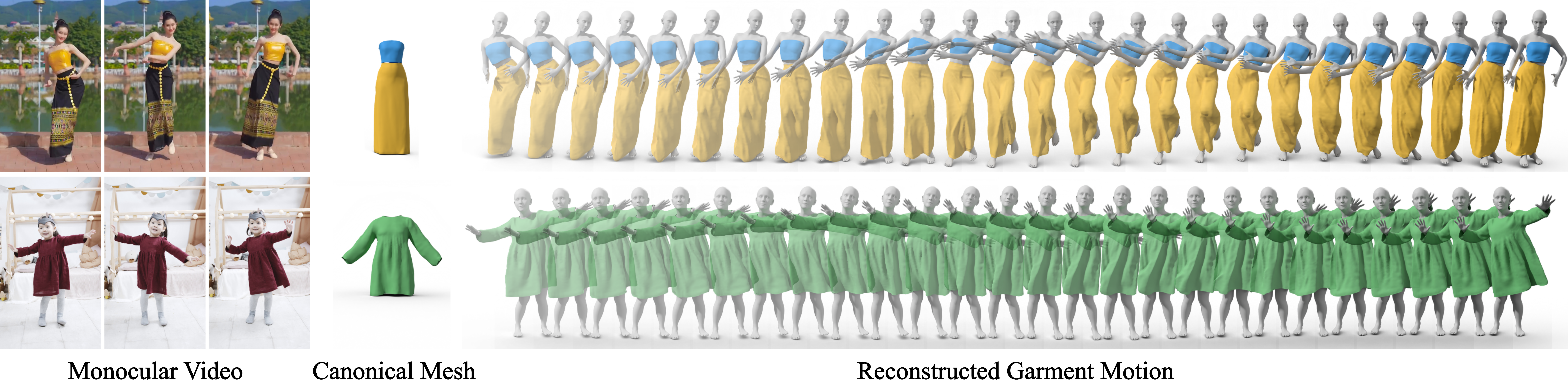}
        \vspace{-6mm}
        \caption{Monocular 4D garment reconstruction. Given a monocular video, our method recovers a canonical garment mesh and its time-varying deformation, preserving mesh connectivity and vertex correspondence throughout the reconstructed sequence.}
        \label{fig:teaser}
    \end{minipage}
    \par\vspace{2em}
}
\makeatother
\maketitle

\flushbottom
\begin{abstract}
Monocular 4D garment reconstruction aims to recover the 3D shape and motion of garments from a single video. Existing methods rely on garment templates or panel parameterizations that limit the range of supported designs. They also enforce temporal consistency either by tying garment motion to the body or through costly per-video optimization. We present DefO-Flow, a flow-matching framework that decouples garment shape from deformation. A shape flow first reconstructs the garment in a canonical A-pose, combining a pretrained 3D shape prior with normal maps fused across frames. A deformation flow then predicts per-frame vertex displacements by completing partial estimates from pixel-to-surface correspondences and depth, using image, geometric, and temporal guidance. Both flows operate on DefO-Voxel, a template-free mesh representation with fixed connectivity that preserves vertex correspondence across frames. To train our model, we introduce DefO-Garment, a synthetic dataset of 4,522 outfit sequences and 9.6M frames with paired canonical and posed meshes. Experiments show that DefO-Flow achieves state-of-the-art accuracy on synthetic data and generalizes to real videos at a fraction of the runtime of competing methods.
\end{abstract}

\section{Introduction}
\label{sec:intro}

Reconstructing garment shape and motion from monocular video underpins applications in fashion design, virtual try-on, telepresence, and VR/AR. Despite recent advances, two key challenges remain: 

\noindent
\textbf{1. Reference representations remain limited.} Garment motion is often modeled by deforming a reference surface that captures the garment's intrinsic shape and structure. Predefined garment templates~\cite{Santesteban19,Patel20,Zhu20a} provide a consistent structure but restrict flexibility across unseen designs~\cite{Casado22,Qiu23a}. Other methods~\cite{Li23d,Dasgupta25} initialize the reference using single-image reconstruction~\cite{Jiang20d}, but occluded geometry remains ambiguous at initialization. Recent work~\cite{You26b} recovers the reference from multiple video frames, yet its parameterization using only two panels still limits the garment structures it can represent. %

\noindent
\textbf{2. Temporal consistency is hard to achieve efficiently.} Applying single-image garment reconstruction methods~\cite{Danerek17,Bhatnagar19,Liu23b,Li23a,Li24a} independently to video frames can produce jitter and implausible garment motion. Body-driven deformation~\cite{Qiu23a,Chen25a,Li23d} can help but excessively restricts garment motion, especially for loosely fitting garments. The methods of~\cite{Guo24a,Dasgupta25} allow more flexibility but require training a model for each sequence. The algorithm of~\cite{You26b} uses temporal diffusion to reconstruct loose-fitting garments over time. It processes sequences without retraining but requires costly post-optimization for its best quality.

To address both issues, we introduce \ours{}, a flow-matching framework with decoupled shape and deformation modeling bridged by a shared mesh representation, which we dub \emph{DefO-Voxel}. It extends the O-Voxel representation of~\cite{Xiang26} with per-frame vertex displacements and is designed to preserve mesh connectivity and vertex correspondence. 
The shape flow first reconstructs a canonical garment shape, taken to be the garment draped on the body in a reference A-pose, from the video. It supports a wide range of garment designs without any predefined template or specific parameterization. 
The deformation flow then uses this canonical shape to recover temporally consistent deformations frame by frame. We integrate image, geometric, and temporal guidance into the inference process to achieve accurate and efficient reconstruction without costly post-optimization.

To learn shape and deformation priors, we construct \emph{DefO-Garment}, a synthetic garment-motion dataset spanning 7,708 garment assets and 915 motion clips. It comprises 4,522 simulated outfit sequences and approximately 9.6M frames, with paired canonical and posed meshes in per-vertex correspondence.

\noindent Our key contributions are: 
\begin{itemize}
    \item \textbf{DefO-Flow}, a flow-matching framework for monocular video that decouples canonical shape generation from time-varying deformation reconstruction.

    \item \textbf{DefO-Voxel}, a shared shape and deformation representation adapted from O-Voxel to support diverse designs while preserving mesh connectivity across frames.

    \item \textbf{DefO-Garment}, a synthetic garment-motion dataset pairing canonical and posed meshes in per-vertex correspondence.
    
\end{itemize}
Our method achieves measurably superior accuracy and generalizes well to real-world videos (Fig.~\ref{fig:teaser}) without post-optimization, at a fraction of competing methods' runtime.

\section{Related Work}
\label{sec:relatedwork}

\subsection{Garment Representations}

Garment representations must capture diverse designs and their deformation over time.
Template meshes~\cite{Patel20} provide explicit connectivity but restrict design variation to predefined topologies.
Point clouds~\cite{pop,Nakayama26} relax these constraints but encode unordered points without surface connectivity.
Implicit representations support varying topology: signed distance functions (SDFs)~\cite{Li22c} approximate garments as watertight thin volumes, while unsigned distance functions (UDFs)~\cite{DeLuigi23} model open surfaces but are harder to train and can yield spurious holes during meshing~\cite{Guillard22b}.
Recent methods~\cite{Korosteleva22,Li23a,dresscode,Liu23,Bian25} encode garment construction through 2D sewing patterns, which are effective but limit the garment structures that can be represented. To remedy this, we build on TRELLIS.2~\cite{Xiang26}, one of several large 3D generative models that provide strong shape priors~\cite{Zhang24a,Xiang25a,Li25c}. We extend its O-Voxel representation with per-frame vertex displacements, which supports diverse designs without templates or panel layouts while preserving vertex identity and connectivity across frames.

\subsection{Static Garment Reconstruction}

Static garment reconstruction methods recover 3D garment shape from images.
Template-based methods~\cite{Bhatnagar19,Jiang20d,Xu26} recover separate garment meshes but restrict shape variation to category-specific templates.
Implicit approaches~\cite{Corona21,Moon22} lift these restrictions through continuous shape representations.
More recent methods infer sewing patterns and their 3D geometry from single images~\cite{Liu23,Bian25,Pham26} or sparse multi-view images~\cite{Li26b}.
Generative priors further improve reconstruction from incomplete observations~\cite{Li24a,Chen26}. For example, diffusion over UV positional maps completes garment geometry~\cite{Li25a}.
This improves single-image shape recovery, but applying these methods independently to video frames does not ensure spatial or temporal consistency.
Geometry inferred in unseen regions can be inconsistent across frames, while independent predictions can produce jittery garment motion and unnatural dynamics~\cite{Jiang22b,Qiu23a,You26b}.
Our framework aligns complementary evidence across video frames to recover the canonical garment shape and its deformation over time relative to this shared reference.

\subsection{Dynamic Garment Reconstruction}
Dynamic garment reconstruction recovers temporally coherent 3D garment geometry from monocular video.
Body-driven approaches~\cite{Feng22a,Casado22,Qiu23a,Li23d,Chen25a} model deformation relative to human pose, but this coupling limits their ability to capture cloth motion independent of the body.
To capture such motion, more flexible models introduce virtual bones or local Jacobian fields~\cite{Guo24a,Dasgupta25}, at the cost of requiring expensive sequence-specific optimization.
Greater deformation flexibility, however, does not resolve ambiguity in occluded regions.
Physical simulation~\cite{Jin26,Chen26a} and learned generative priors~\cite{Yu26,You26b} address this ambiguity by constraining plausible garment geometry and motion. Among them, DMap-Dynamic~\cite{You26b} uses spatio-temporal diffusion in pattern coordinates, but its two-panel parameterization restricts garment structure, and it adds post-optimization for refined reconstructions.
Our deformation flow combines a learned motion prior with partial displacement constraints derived from images to infer complete garment deformation.
Guidance at inference time aligns the reconstructed surface with observations without any post-optimization.

\begin{figure*}[t]
    \centering
    \includegraphics[width=\textwidth]{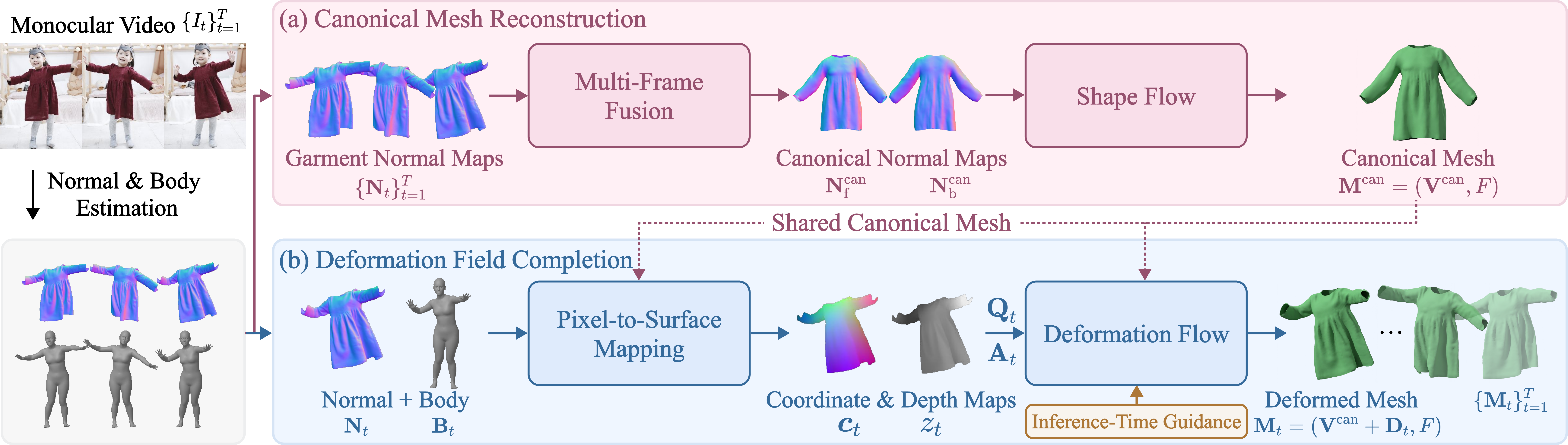}
    \caption{\textbf{Shape and motion flows.}
    (a) \textbf{Canonical Mesh Reconstruction:}
Multi-frame fusion predicts front and back canonical normal maps
$\mathbf{N}^{\mathrm{can}}_{\mathrm{f}}$ and
$\mathbf{N}^{\mathrm{can}}_{\mathrm{b}}$, which condition the shape flow
to generate a shared canonical garment mesh $\mathbf{M}^{\mathrm{can}}$
draped on an A-pose body.
(b) \textbf{Deformation Field Completion:} Predicted pixel-to-surface correspondences $\mathbf{c}_t$ and depth $z_t$ yield partial
displacement estimates for the visible region.
    The deformation flow then completes these estimates into a displacement field over the entire mesh, including its occluded regions.
    Image, geometric, and temporal guidance steers the process, while shared connectivity preserves vertex correspondences.}
    \label{fig:pipeline}
    \vspace{-2mm}
\end{figure*}

\section{Method}
\label{sec:method}

\ours{} decouples canonical shape from per-frame deformation to reconstruct temporally consistent garment meshes from monocular video.
After an overview (Sec.~\ref{sec:method-overview}) and O-Voxel preliminaries (Sec.~\ref{subsec:method_preliminaries}), we describe \defo{}, the shape flow, and the deformation flow (Secs.~\ref{subsec:method_dyno_voxel}--\ref{subsec:method_deformation}).

\subsection{Overview}
\label{sec:method-overview}

Given a monocular video $\{I_t\}_{t=1}^{T}$ with estimated per-frame garment masks $\mathbf{S}_t$, garment normal maps $\mathbf{N}_t$, and body meshes $\mathbf{B}_t$, our goal is to reconstruct a garment mesh sequence $\{\mathbf{M}_t\}_{t=1}^{T}$ whose vertices correspond across frames.
Since the garment design remains fixed while its shape changes with body motion, we decompose each $\mathbf{M}_t$ into a shared \emph{canonical mesh} $\mathbf{M}^{\mathrm{can}}$ and a per-frame displacement field $\mathbf{D}_t$.
We define $\mathbf{M}^{\mathrm{can}}$ as the garment draped on the body in an A-pose, and we express all vertex positions and displacements in this \emph{canonical space}.

Fig.~\ref{fig:pipeline} illustrates our pipeline.
The shape branch (top) fuses normal maps from a few informative frames to predict front and back \emph{canonical normal maps}, $\mathbf{N}^{\mathrm{can}}_{\mathrm{f}}$ and $\mathbf{N}^{\mathrm{can}}_{\mathrm{b}}$.
These maps represent the garment's surface normals in the canonical A-pose, rendered from fixed frontal and rear viewpoints.
They are used to condition a shape flow that generates $\mathbf{M}^{\mathrm{can}}$ (Sec.~\ref{subsec:method_canonical_shape}).
The deformation branch (bottom) maps garment pixels to the canonical surface to obtain partial displacement estimates.
A deformation flow then completes these into the full displacement field $\mathbf{D}_t$ (Sec.~\ref{subsec:method_deformation}).
During inference, image, geometric, and temporal guidance keeps the result consistent with the observations and coherent over time.
The two flows are linked by \defo{}, our extension of O-Voxel~\cite{Xiang26}, which shares canonical geometry and connectivity across all frames and varies only the per-vertex displacements (Secs.~\ref{subsec:method_preliminaries}--\ref{subsec:method_dyno_voxel}).

\subsection{Preliminaries: O-Voxel}
\label{subsec:method_preliminaries}

Our representation builds on O-Voxel, the sparse voxel structure of TRELLIS.2~\cite{Xiang26}, summarized below.

\parag{Representation.}

\begin{figure}[t]
    \centering
    \includegraphics[width=\linewidth]{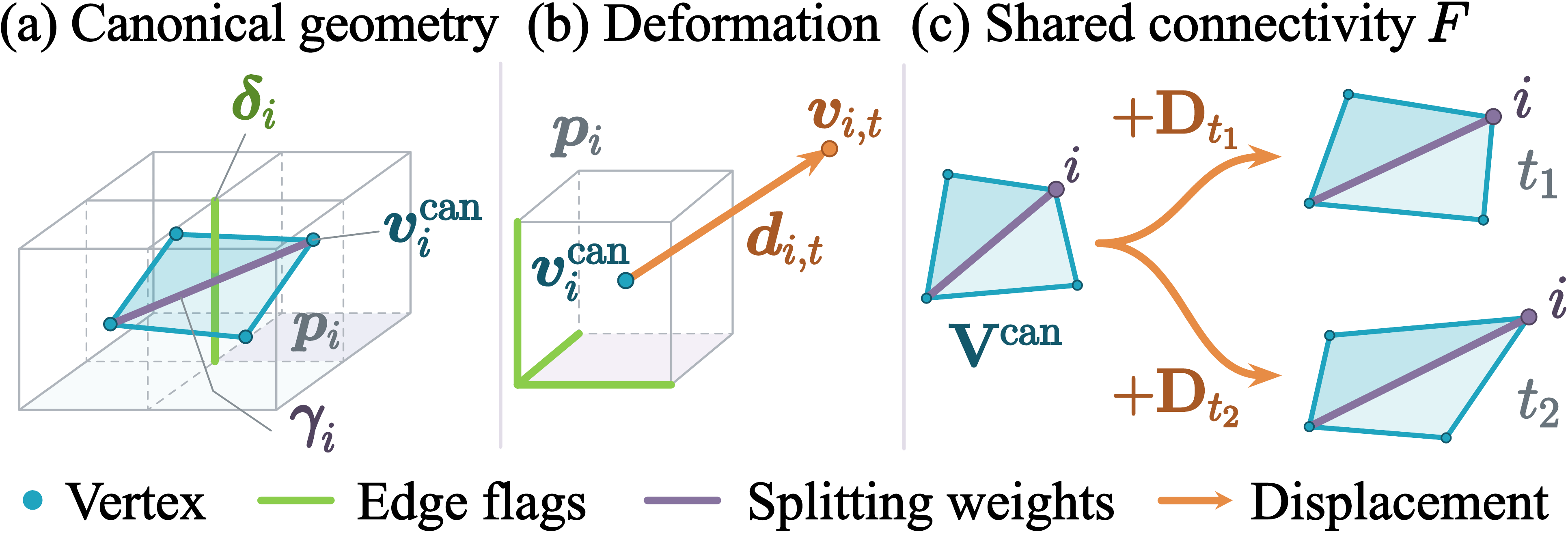}
    \caption{\textbf{DefO-Voxel couples canonical geometry with per-frame deformation.}
    (a) Vertex positions, edge-intersection flags, and splitting weights define the canonical mesh.
    (b) Displaced vertices may leave their reference cells, while cell indices remain fixed.
    (c) All frames share connectivity $F$ and vertex indices.}
    \label{fig:dyno_voxel}
    \vspace{-2mm}
\end{figure}

O-Voxel represents a 3D surface on an $N\times N\times N$ grid in which only the $L\ll N^3$ cells it crosses are active.
Each active cell stores geometric attributes $\boldsymbol{f}_i^{\mathrm{shape}}=\left(\boldsymbol{v}_i,\boldsymbol{\delta}_i,\gamma_i\right)$ and material attributes $\boldsymbol{f}_i^{\mathrm{mat}}$, where $\boldsymbol{v}_i\in\mathbb{R}^3$ are the 3D coordinates of a vertex inside the cell, $\boldsymbol{\delta}_i\in\{0,1\}^3$ are binary flags indicating  whether the surface intersects one of three designated cell edges. Each intersected edge yields a quad connecting the vertices of the four cells that share it, and the splitting weights $\gamma_i$ determine how the quad is divided into two triangles.
Thus the full O-Voxel representation becomes 
\begin{equation}
    \boldsymbol{f}=\left\{\left(\boldsymbol{p}_i,\boldsymbol{f}_i^{\mathrm{shape}},\boldsymbol{f}_i^{\mathrm{mat}}\right)\right\}_{i=1}^{L} \; ,
    \label{eq:ovoxel}
\end{equation}
where $\boldsymbol{p}_i$ denotes the grid coordinate of the $i$-th active cell. 
The geometric attributes encode a triangle mesh through a \emph{Flexible Dual Grid} (Fig.~\ref{fig:dyno_voxel}(a)). The vertex positions form $\mathbf{V}=[\boldsymbol{v}_1\,\cdots\,\boldsymbol{v}_L]^\top\in\mathbb{R}^{L\times3}$, while $\boldsymbol{\delta}$ and $\gamma$ determine the faces $F$. Thus, Eq.~\ref{eq:ovoxel} fully specifies the mesh $(\mathbf{V},F)$.

\parag{Generation.}
TRELLIS.2 generates O-Voxels from a single image in a coarse-to-fine manner using flow matching.
A sparse-structure flow first generates the set $\Omega$ of active cells on a coarse latent grid.
With $\Omega$ fixed, a geometry flow generates latent features $\mathbf{Z}$ at these cells.
The decoder $\mathcal{D}_{\mathrm{geo}}$ of a sparse geometry autoencoder then upsamples the features into the full-resolution active cells and their geometric attributes.
We omit the subsequent material stage for $\boldsymbol{f}^{\mathrm{mat}}$.

\subsection{DefO-Voxel: Bridging Shape and Deformation}
\label{subsec:method_dyno_voxel}

O-Voxel represents a static shape. Using it to encode each frame of a deforming garment independently would change the active cells, the number of vertices, and the connectivity over time, and thus lose vertex correspondence across the sequence. 

Instead, we introduce \defo{} that keeps the canonical grid fixed and attaches the per-frame motion to its cells (Fig.~\ref{fig:dyno_voxel}).
We omit the material attributes, retain the geometric attributes as canonical attributes $\boldsymbol{f}_i^{\mathrm{can}}=(\boldsymbol{v}_i^{\mathrm{can}},\boldsymbol{\delta}_i,\gamma_i)$, and add a displacement $\boldsymbol{d}_{i,t}\in\mathbb{R}^3$. For each frame $t$, we write
\begin{equation}
    \boldsymbol{f}_t=\left\{\left(\boldsymbol{p}_i,\boldsymbol{f}_i^{\mathrm{can}},\boldsymbol{d}_{i,t}\right)\right\}_{i=1}^{L} \; , 
    \label{eq:dyno_representation}
\end{equation}
and only the displacements vary over time.
The canonical attributes define the canonical mesh $\mathbf{M}^{\mathrm{can}}=(\mathbf{V}^{\mathrm{can}},F)$ (Sec.~\ref{subsec:method_preliminaries}), and at frame $t$, vertex $i$ moves to $\boldsymbol{v}_{i,t}=\boldsymbol{v}_i^{\mathrm{can}}+\boldsymbol{d}_{i,t}$.
Stacking the displacements $\{\boldsymbol{d}_{i,t}\}_{i=1}^{L}$ into $\mathbf{D}_t\in\mathbb{R}^{L\times3}$ yields the deformed mesh
\begin{equation}
    \mathbf{M}_t=\left(\mathbf{V}^{\mathrm{can}}+\mathbf{D}_t,\,F\right).
    \label{eq:dyno_reconstruction}
\end{equation}
Displaced vertices can leave their reference cells while retaining their original grid coordinates $\boldsymbol{p}_i$ (Fig.~\ref{fig:dyno_voxel}(b)) but the connectivity $F$ is shared by all frames (Fig.~\ref{fig:dyno_voxel}(c)).

This separation maps directly onto our two flows.
The shape flow generates the frame-independent components $(\boldsymbol{p}_i,\boldsymbol{f}_i^{\mathrm{can}})$, and the deformation flow predicts only the displacements $\boldsymbol{d}_{i,t}$.
Since each active cell carries exactly one vertex, the deformation flow can operate directly on $\mathbf{M}^{\mathrm{can}}$.
Like template-based methods~\cite{Santesteban19,Patel20}, \defo{} thus provides vertex correspondence by construction, but without requiring a predefined template.

\subsection{Shape Flow}
\label{subsec:method_canonical_shape}

Individual frames provide only partial, pose-dependent observations of the garment, whereas the full sequence provides complementary views.
The shape branch therefore aggregates selected frames into canonical normal maps (Sec.~\ref{subsubsec:canonical_fusion}), which condition the generation of the canonical mesh $\mathbf{M}^{\mathrm{can}}$ (Sec.~\ref{subsubsec:canonical_generation}).

\subsubsection{Multi-Frame Fusion for Canonical Observations}
\label{subsubsec:canonical_fusion}

To limit redundancy and computational cost, we select a compact subset of informative frames.
Frames are ranked by pose similarity to the A-pose, viewing direction, occlusion, and visible garment area.
A frame encoder converts each selected normal map into per-pixel features that encode local garment geometry, together with confidence scores.
Using the A-pose body as a reference, we estimate a canonical 3D location $(x,y,z)$ for each pixel and use its planar coordinates $(x,y)$ to place the corresponding feature on front and back 2D grids, termed canvases.
At each canvas location, features from different frames are fused by confidence-weighted averaging.
This order-independent aggregation produces fixed-size canvases from a variable number of input frames.
A U-Net decodes the canvases into $\mathbf{N}^{\mathrm{can}}_{\mathrm{f}}$, $\mathbf{N}^{\mathrm{can}}_{\mathrm{b}}$, and the corresponding garment masks.
Details are provided in Supplementary Material Sec.~\ref{sec:supp_canonical_shape}.

\subsubsection{Flow-Based Canonical Geometry Generation}
\label{subsubsec:canonical_generation}

We build on the two-stage flows of TRELLIS.2 (Sec.~\ref{subsec:method_preliminaries}) and replace single-image RGB conditioning with the two canonical normal maps.
Both maps are encoded into image tokens, and a learned view embedding distinguishes front from back.
The concatenated tokens condition both the sparse-structure flow and the geometry flow.
The sparse-structure flow generates the active cells $\Omega$, the geometry flow generates latent features $\mathbf{Z}$ on $\Omega$, and the decoder predicts the canonical attributes
\begin{equation}
    \left\{\left(\boldsymbol{p}_i,\boldsymbol{f}_i^{\mathrm{can}}\right)\right\}_{i=1}^{L}
    =\mathcal{D}_{\mathrm{geo}}(\Omega,\mathbf{Z}),
    \label{eq:canonical_decoding}
\end{equation}
from which $\mathbf{M}^{\mathrm{can}}$ is extracted (Sec.~\ref{subsec:method_preliminaries}).
We fine-tune both flows on garments using ground-truth canonical normal maps.
At inference, they are conditioned on the fused maps (Sec.~\ref{subsubsec:canonical_fusion}).
Implementation details are provided in Sec.~\ref{subsec:implement} and Supplementary Material Sec.~\ref{sec:supp_shape_generation}.

\subsection{Deformation Flow}
\label{subsec:method_deformation}

With $\mathbf{M}^{\mathrm{can}}$ fixed, the deformation branch estimates the displacement field $\mathbf{D}_t$ for each frame in two steps.
Garment pixels are mapped to points on the canonical surface, yielding displacement estimates for its visible part (Sec.~\ref{subsubsec:pixel_surface_mapping}).
The deformation flow then turns these partial estimates into a displacement field over the entire mesh, including its occluded regions (Sec.~\ref{subsubsec:deformation_completion}).
During sampling, inference-time guidance enforces consistency with the observations and across frames (Sec.~\ref{subsubsec:inference_guidance}).

\subsubsection{Pixel-to-Surface Mapping}
\label{subsubsec:pixel_surface_mapping}

\begin{figure}[htbp]
    \centering
    \includegraphics[width=\linewidth]{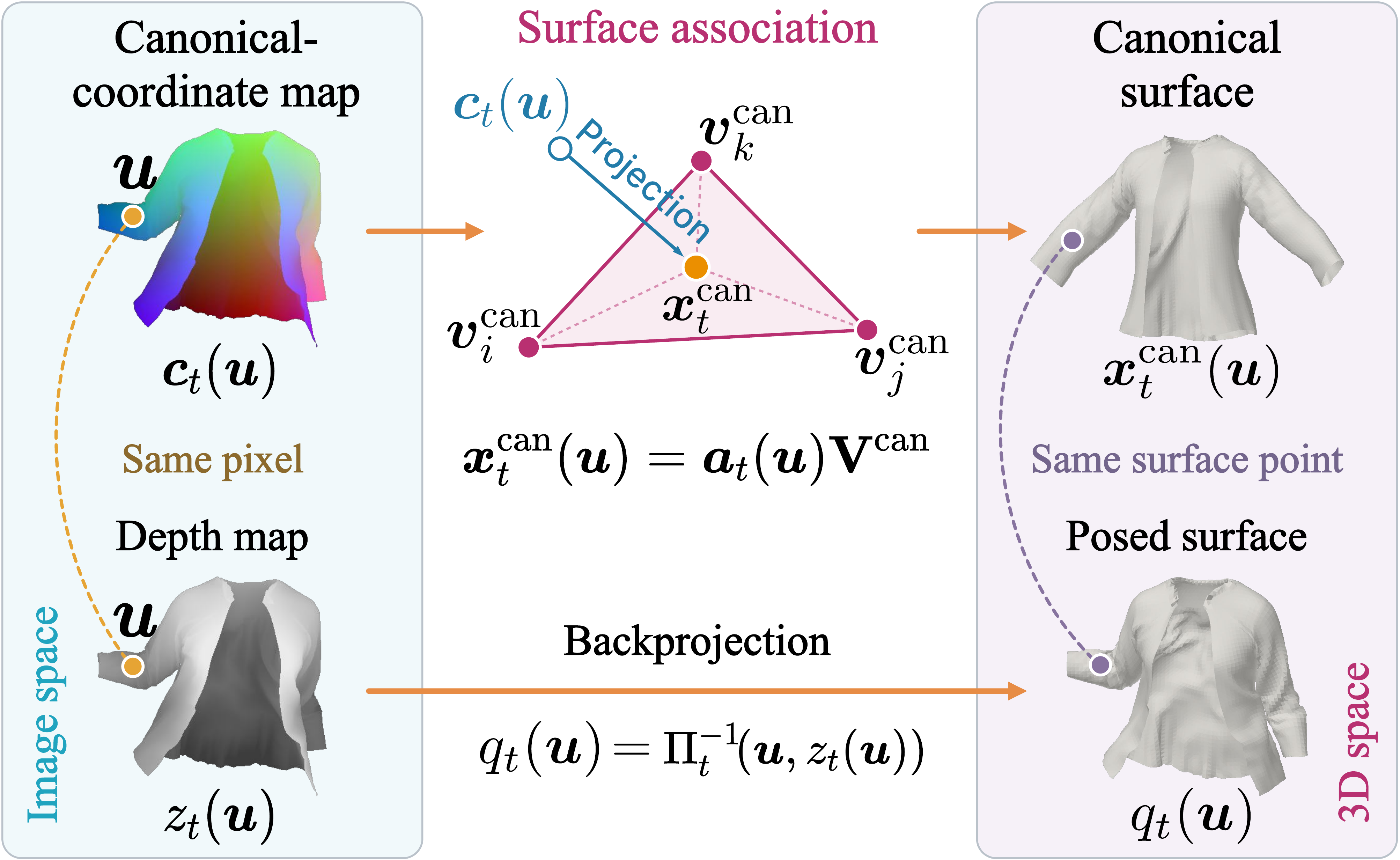}
    \caption{\textbf{Pixel-to-surface mapping.} For the same pixel, we project its predicted canonical coordinate onto the canonical mesh (top) and backproject its depth to a posed 3D position (bottom). $\boldsymbol{q}_t(\boldsymbol{u}) - \boldsymbol{x}^{\mathrm{can}}_t(\boldsymbol{u})$ gives the displacement of the surface point.}
    \label{fig:pixel_surface_mapping}
    \vspace{-2mm}
\end{figure}

The deformation flow requires observations defined on the canonical mesh, whereas masks and normals are defined in image space.
Moreover, these image cues do not determine which surface point each pixel depicts.
As a result, tangential motion along the surface remains ambiguous, and normals additionally lack absolute depth.
We therefore predict pixel-to-surface correspondences together with per-pixel depth.
These lift the image observations to 3D displacement constraints on the vertices of $\mathbf{M}^{\mathrm{can}}$.

Specifically, an image-space network predicts, for each garment pixel $\boldsymbol{u}$, its canonical coordinate $\boldsymbol{c}_t(\boldsymbol{u})\in\mathbb{R}^3$ and its depth $z_t(\boldsymbol{u})$ (Fig.~\ref{fig:pixel_surface_mapping}).
The network is conditioned on the garment normals $\mathbf{N}_t$, the mask $\mathbf{S}_t$, the canonical mesh $\mathbf{M}^{\mathrm{can}}$, the posed body $\mathbf{B}_t$, and the camera projection $\Pi_t$.
Here, $\Pi_t$ maps 3D points to image coordinates using the estimated camera parameters of frame $t$.

Since the predicted coordinate need not lie on $\mathbf{M}^{\mathrm{can}}$, we project $\boldsymbol{c}_t(\boldsymbol{u})$ onto its closest surface point $\boldsymbol{x}^{\mathrm{can}}_t(\boldsymbol{u})$ (Fig.~\ref{fig:pixel_surface_mapping}, top).
This point is a convex combination of the vertices of the associated triangle:
\begin{equation*}
    \boldsymbol{x}^{\mathrm{can}}_t(\boldsymbol{u})=\boldsymbol{a}_t(\boldsymbol{u})\,\mathbf{V}^{\mathrm{can}},
\end{equation*}
where the sparse row vector $\boldsymbol{a}_t(\boldsymbol{u})\in\mathbb{R}^{1\times L}$ holds the three barycentric weights at the indices of the triangle's vertices and zeros elsewhere.
In parallel, backprojecting the predicted depth yields the posed 3D position of the same pixel (Fig.~\ref{fig:pixel_surface_mapping}, bottom)
\begin{equation}
    \boldsymbol{q}_t(\boldsymbol{u})=\Pi_t^{-1}\!\left(\boldsymbol{u},z_t(\boldsymbol{u})\right) \; ,
    \label{eq:pixel_surface_pair}
\end{equation}
expressed in the coordinate system and scale of $\mathbf{V}^{\mathrm{can}}$.
Since connectivity and vertex indices are shared across frames, the same barycentric weights locate this point on the deformed mesh, and its displacement is $\boldsymbol{a}_t(\boldsymbol{u})\mathbf{D}_t$.
Stacking the rows $\boldsymbol{a}_t(\boldsymbol{u})$ and positions $\boldsymbol{q}_t(\boldsymbol{u})$ of all valid pixels into $\mathbf{A}_t$ and $\mathbf{Q}_t$ yields the partial displacement constraints
\begin{equation}
    \mathbf{A}_t\mathbf{D}_t\approx\mathbf{Q}_t-\mathbf{A}_t\mathbf{V}^{\mathrm{can}},
    \label{eq:deformation_observations}
\end{equation}
which serve as soft conditions for the deformation flow.

\subsubsection{Flow-Based Deformation Field Completion}
\label{subsubsec:deformation_completion}

The constraints cover only the visible part of the garment.
The deformation flow completes the displacement field with a learned prior conditioned on these constraints and the body geometry:
\begin{equation}
    \frac{\mathrm{d}\mathbf{D}_t(\tau)}{\mathrm{d}\tau}
    =v_\theta^{\mathrm{def}}\!\left(\mathbf{D}_t(\tau),\tau\mid\mathbf{h}_t\right),
    \label{eq:deformation_completion_flow}
\end{equation}
where $\tau\in[0,1]$ denotes flow time and $\mathbf{h}_t=(\mathbf{M}^{\mathrm{can}},\mathbf{B}_t$$,$ $\mathbf{A}_t,\mathbf{Q}_t)$.
The velocity field $v_\theta^{\mathrm{def}}$ is a U-Net that propagates the conditions across the surface to unobserved regions.
Starting from $\mathbf{D}_t(0)=\mathbf{0}$, we integrate the flow to $\tau=1$ to obtain $\mathbf{D}_t=\mathbf{D}_t(1)$ and reconstruct $\mathbf{M}_t$ via Eq.~\ref{eq:dyno_reconstruction}.

\subsubsection{Inference-Time Guidance}
\label{subsubsec:inference_guidance}
\label{sec:method-guidance}

During sampling, we steer the flow with three guidance objectives that promote agreement with the observations, plausible geometry, and temporal coherence.
Since these objectives assess the final reconstruction, we evaluate them on an estimate of the endpoint, obtained by extrapolating the current state to $\tau=1$ along the predicted velocity:
\begin{equation}
\begin{aligned}
    \widehat{\mathbf{V}}_t
    ={}&\mathbf{V}^{\mathrm{can}}+\mathbf{D}_t(\tau)\\
    &+(1-\tau)\,v_\theta^{\mathrm{def}}\!\left(\mathbf{D}_t(\tau),\tau\mid\mathbf{h}_t\right).
\end{aligned}
\label{eq:deformation_guidance_endpoint}
\end{equation}
The image objective $E_{\mathrm{img}}$ aligns the rendered silhouette and visible normals of $\widehat{\mathbf{V}}_t$ with $\mathbf{S}_t$ and $\mathbf{N}_t$.
The geometric objective $E_{\mathrm{geo}}$ penalizes body penetration, excessive stretching, and incorrect layer ordering.
The temporal objective $E_{\mathrm{temp}}$ penalizes abrupt changes in vertex motion across frames.
For each objective $E_\ell$, where $\ell\in\{\mathrm{img},\mathrm{geo},\mathrm{temp}\}$, the guidance operator $\mathcal{G}_\ell$ computes a gradient-based displacement update:
\begin{equation}
    \mathbf{g}_{\ell,t}
    =\mathcal{G}_\ell\!\left(
    E_\ell,\widehat{\mathbf{V}}_t,\mathbf{D}_t(\tau),\tau
    \right).
    \label{eq:deformation_guidance_gradient}
\end{equation}
The updates are subtracted from each Euler step:
\begin{equation}
    \mathbf{D}_t(\tau+\Delta\tau)=\mathbf{D}_t(\tau)+\Delta\tau\,v_\theta^{\mathrm{def}}-\sum_{\ell}\mathbf{g}_{\ell,t},
    \label{eq:deformation_guided_update}
\end{equation}
where $v_\theta^{\mathrm{def}}$ is evaluated as in Eq.~\ref{eq:deformation_completion_flow}.
The details of the objectives are provided in Supplementary Material Sec.~\ref{sec:supp_deformation_reconstruction}.

\begin{table*}[!t]
    \centering
    \caption{\textbf{Quantitative comparison on DefO-Garment.}
    ``--'' indicates garments not reconstructed. Best and second-best results are bold and underlined, respectively.
    DMap-Dynamic is shown before ($^\ast$) and after post-optimization.
    }
    \label{tab:compare_sota}
    \small
    \vspace{-2mm}
    \setlength{\tabcolsep}{1.5pt}
    \renewcommand{\arraystretch}{1.1}
    \begin{tabular*}{\textwidth}{@{\extracolsep{\fill}}l*{15}{r}@{}}
        \toprule
        \multirow{3}{*}[-\dimexpr\aboverulesep+\belowrulesep+\cmidrulewidth\relax]{Method} & \multicolumn{4}{c}{Seq.~1} & \multicolumn{2}{c}{Seq.~2} & \multicolumn{4}{c}{Seq.~3} & \multicolumn{4}{c}{Seq.~4} & \multirow{3}{*}[-\dimexpr\aboverulesep+\belowrulesep+\cmidrulewidth\relax]{\shortstack{Time\\(s/frame)}} \\
        \cmidrule(lr){2-5}\cmidrule(lr){6-7}\cmidrule(lr){8-11}\cmidrule(lr){12-15}
        & \multicolumn{2}{c}{T-shirt} & \multicolumn{2}{c}{Skirt} & \multicolumn{2}{c}{Dress} & \multicolumn{2}{c}{Jacket} & \multicolumn{2}{c}{Skirt} & \multicolumn{2}{c}{Top} & \multicolumn{2}{c}{Trousers} & \\
        \cmidrule(lr){2-3}\cmidrule(lr){4-5}\cmidrule(lr){6-7}\cmidrule(lr){8-9}\cmidrule(lr){10-11}\cmidrule(lr){12-13}\cmidrule(lr){14-15}
        & CD $\downarrow$ & NC $\uparrow$ & CD $\downarrow$ & NC $\uparrow$ & CD $\downarrow$ & NC $\uparrow$ & CD $\downarrow$ & NC $\uparrow$ & CD $\downarrow$ & NC $\uparrow$ & CD $\downarrow$ & NC $\uparrow$ & CD $\downarrow$ & NC $\uparrow$ & \\
        \midrule
        REC-MV~\cite{Qiu23a} & 8.10 & 0.872 & 18.67 & 0.855 & 49.46 & 0.696 & 12.90 & 0.868 & 32.62 & \underline{0.771} & \underline{6.86} & 0.922 & 17.25 & 0.821 & 989 \\
        ReLoo~\cite{Guo24a} & 17.63 & 0.816 & 30.41 & 0.824 & 138.63 & 0.593 & 34.25 & 0.844 & 42.02 & 0.722 & 19.23 & 0.825 & 42.09 & 0.702 & 903 \\
        DGarment~\cite{Li23d} & 9.36 & 0.868 & \underline{18.19} & \underline{0.901} & 36.52 & 0.719 & 10.92 & \underline{0.912} & 41.23 & 0.750 & 11.30 & \underline{0.925} & 13.84 & 0.881 & 69 \\
        D$^3$-Human~\cite{Chen25a} & \multicolumn{2}{c}{--} & 20.66 & 0.836 & 30.50 & 0.662 & \multicolumn{2}{c}{--} & 41.90 & 0.686 & \multicolumn{2}{c}{--} & 11.12 & 0.851 & 128 \\
        NGD~\cite{Dasgupta25} & 11.67 & 0.843 & 20.33 & 0.871 & 35.72 & 0.702 & \underline{9.50} & 0.910 & 33.23 & 0.754 & 17.54 & 0.833 & 15.03 & 0.821 & \underline{67} \\
        DMap-Dynamic$^\ast$~\cite{You26b} & 8.13 & 0.861 & 20.14 & 0.891 & 28.20 & 0.727 & 13.43 & 0.892 & 31.19 & 0.749 & 31.16 & 0.866 & 10.59 & 0.888 & 207\\
        DMap-Dynamic~\cite{You26b} & \textbf{6.42} & \underline{0.879} & 20.06 & 0.899 & \underline{25.86} & \underline{0.735} & 10.76 & 0.905 & \underline{30.35} & 0.755 & 17.48 & 0.880 & \underline{8.27} & \textbf{0.898} & 448 \\
        \midrule
        DefO-Flow (Ours) & \underline{7.71} & \textbf{0.881} & \textbf{11.75} & \textbf{0.909} & \textbf{16.99} & \textbf{0.752} & \textbf{6.09} & \textbf{0.931} & \textbf{21.84} & \textbf{0.821} & \textbf{4.33} & \textbf{0.946} & \textbf{7.98} & \underline{0.891} & \textbf{35} \\
        \bottomrule
    \end{tabular*}
    \vspace{-2mm}
\end{table*}

\section{Experiments}
\label{sec:exp}

\begin{figure}[!t]
    \centering
    \includegraphics[width=0.96\linewidth]{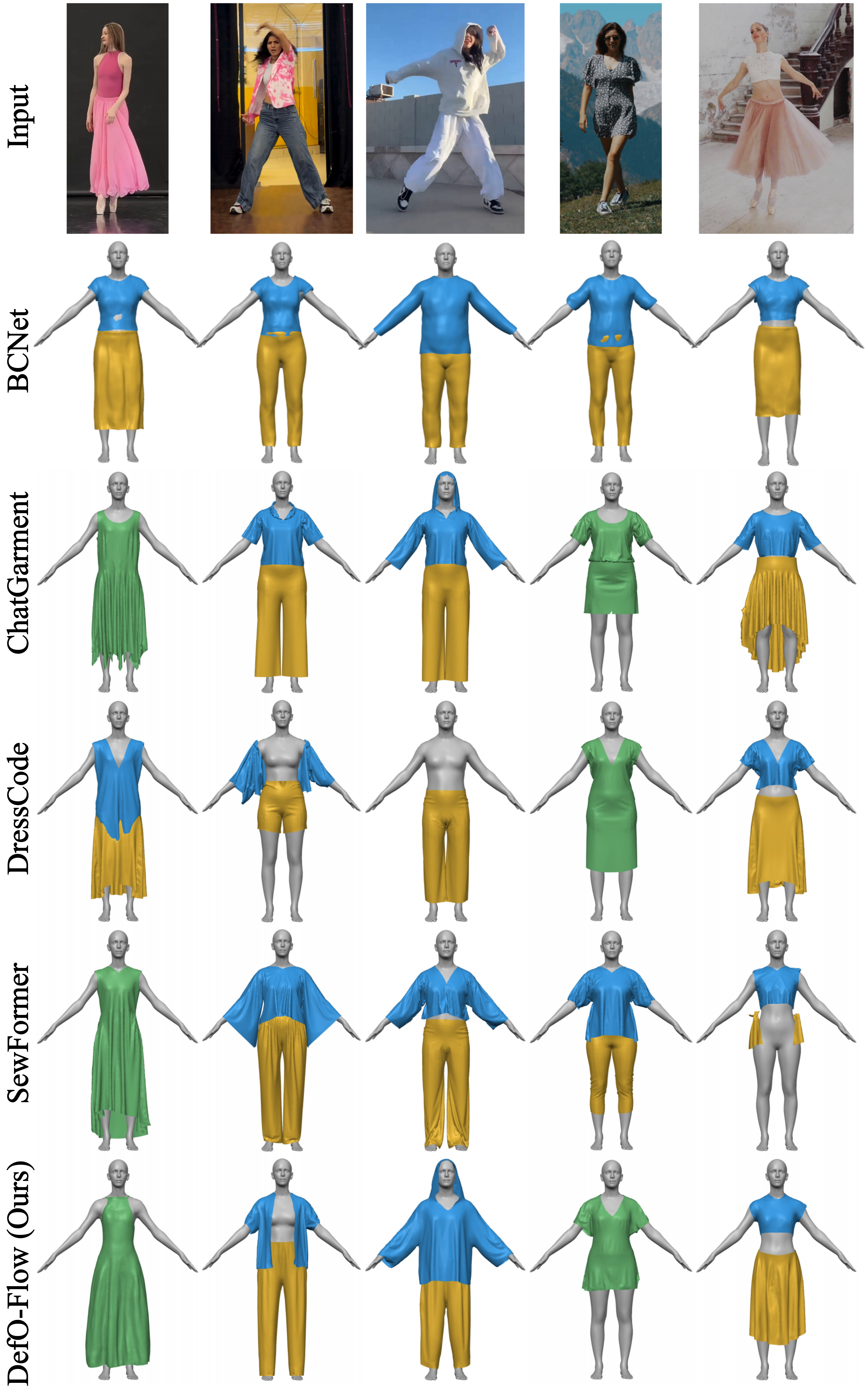}
    \vspace{-2mm}
    \caption{\textbf{Canonical shape reconstruction on real videos.} Representative video frames and reconstructed canonical garments.
    }
    \label{fig:canonical-comp}
    \vspace{-2mm}
\end{figure}

\subsection{Datasets and Evaluation Metrics}
\label{subsec:data_metric}

\noindent \textbf{Datasets.}
We construct our synthetic garment-motion training dataset \defg by pairing 7,708 garment assets from GarmentCodeDataV2~\cite{Korosteleva24} and CLOTH3D~\cite{Bertiche20} with 915 motion clips from AMASS~\cite{Mahmood19}.
Each outfit consists of either a one-piece garment or an upper--lower garment pair and is simulated on a SMPL~\cite{Loper15} body in Marvelous Designer~\cite{CLO26} at 60\,fps.
Simulation begins with an A-pose settling stage whose final frame defines the canonical mesh.
The body then transitions to the AMASS clip's initial pose and, after a brief hold, follows its motion.
Consistent vertex indexing preserves one-to-one correspondences between canonical and posed meshes throughout the sequence.
We convert these meshes into \defo meshes, expressing each posed frame through the shared canonical and frame-dependent deformation attributes of Eq.~\ref{eq:dyno_representation}.
This unified representation provides aligned supervision for the shape and deformation flows, complemented by rendered normals, masks, depth, and per-pixel 3D coordinates on the canonical garment surface.
The final dataset contains 4,522 outfit sequences comprising 8,154 garment--motion pairs and approximately 9.6M frames.
The training/validation/test sets contain 4,165/200/157 outfit sequences and 7,511/360/283 garment--motion pairs, respectively.
Both garment assets and source motion clips are disjoint across splits.
Synthesis details are given in Supplementary Material Sec.~\ref{sec:data-synthesis}.

\noindent \textbf{Evaluation Metrics.}
Following DMap~\cite{Li25a}, we compare reconstructed meshes with ground truth using Chamfer Distance (CD, mm) and Normal Consistency (NC), and masks using Intersection over Union (IoU). Lower CD and higher NC and IoU are better.

\begin{figure*}[!t]
    \centering
    \includegraphics[width=\textwidth]{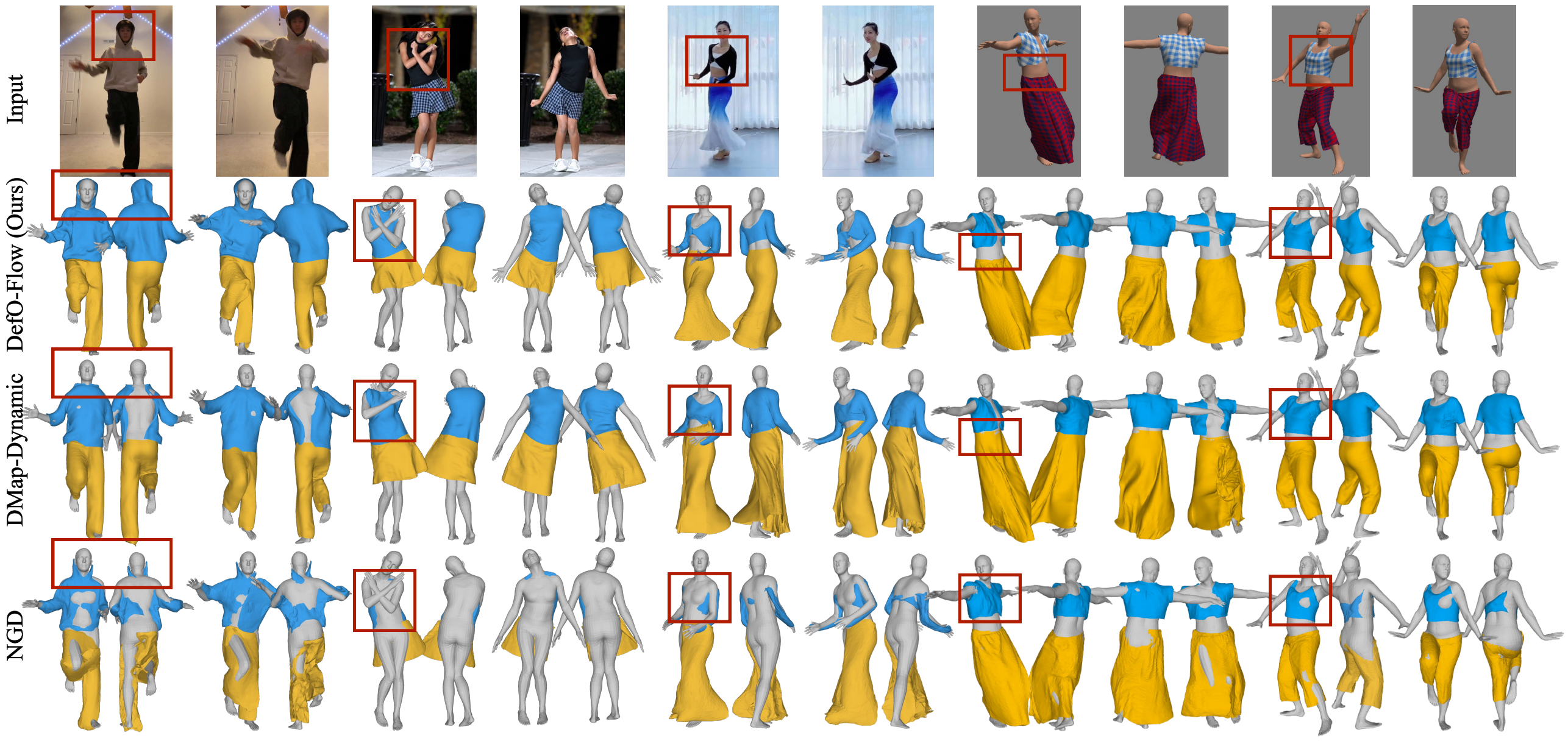}
    \vspace{-8mm}
    \caption{\textbf{Recovering deformations across diverse garment designs.} Qualitative comparison with DMap-Dynamic and NGD on real videos (left) and synthetic sequences (right). Each input frame is paired with front and back views of the reconstructed garments. Highlighted regions show better preservation of garment structures and fewer visible body-garment intersections with our method.}
    \label{fig:deformation-mix}
    \vspace{-2mm}
\end{figure*}

\subsection{Implementation Details}
\label{subsec:implement}

\noindent \textbf{Training.}
We train the modules in stages on \defg.
The multi-frame fusion network (Sec.~\ref{subsubsec:canonical_fusion}) combines a convolutional frame encoder, canonical feature aggregation, and a U-Net decoder to predict front and back canonical normal maps and masks from a variable number of input normal maps.
For canonical geometry generation (Sec.~\ref{subsubsec:canonical_generation}), we fine-tune the sparse geometry autoencoder and the sparse-structure and geometry flows of TRELLIS.2~\cite{Xiang26}.
Both flows use LoRA-adapted transformer backbones conditioned on features that a frozen DINOv3~\cite{Simeoni25} encoder extracts from ground-truth canonical normal maps.
We then train the pixel-to-surface mapping network (Sec.~\ref{subsubsec:pixel_surface_mapping}), a conditional image-space U-Net, to predict per-pixel canonical coordinates and depth.
Finally, with the other modules frozen, we train the mesh U-Net deformation flow (Sec.~\ref{subsubsec:deformation_completion}) to complete displacement fields from partial estimates and body geometry.
Architecture details are in Secs.~\ref{sec:supp_canonical_shape} and~\ref{sec:supp_deformation_reconstruction} of the supplementary.

\noindent \textbf{Inference.}
For real videos, HumanFoV~\cite{Patel25} estimates camera parameters and SAM 3D Body~\cite{Yang26b} predicts body meshes.
F2S Video~\cite{Miao26} and SAM 3.1~\cite{Meta26} provide garment normal maps and masks, respectively.
The fusion network (Sec.~\ref{subsubsec:canonical_fusion}) accepts a variable number of normal maps, using 8 frames by default for canonical shape generation.
For each video frame, the deformation flow completes the displacement field on the shared canonical mesh using partial displacement estimates and body geometry, with image, geometric, and temporal guidance.
All flows use 50 Euler steps, with network weights and mesh connectivity fixed during deformation reconstruction.
Synthetic evaluation uses \defg{} normals, masks, cameras, and SMPL-X bodies fitted to the AMASS SMPL sequence.

\subsection{Comparison with State-of-the-Art Methods}
\label{subsec:comp_sota}

\begin{figure}[tp]
    \centering
    \includegraphics[width=\linewidth]{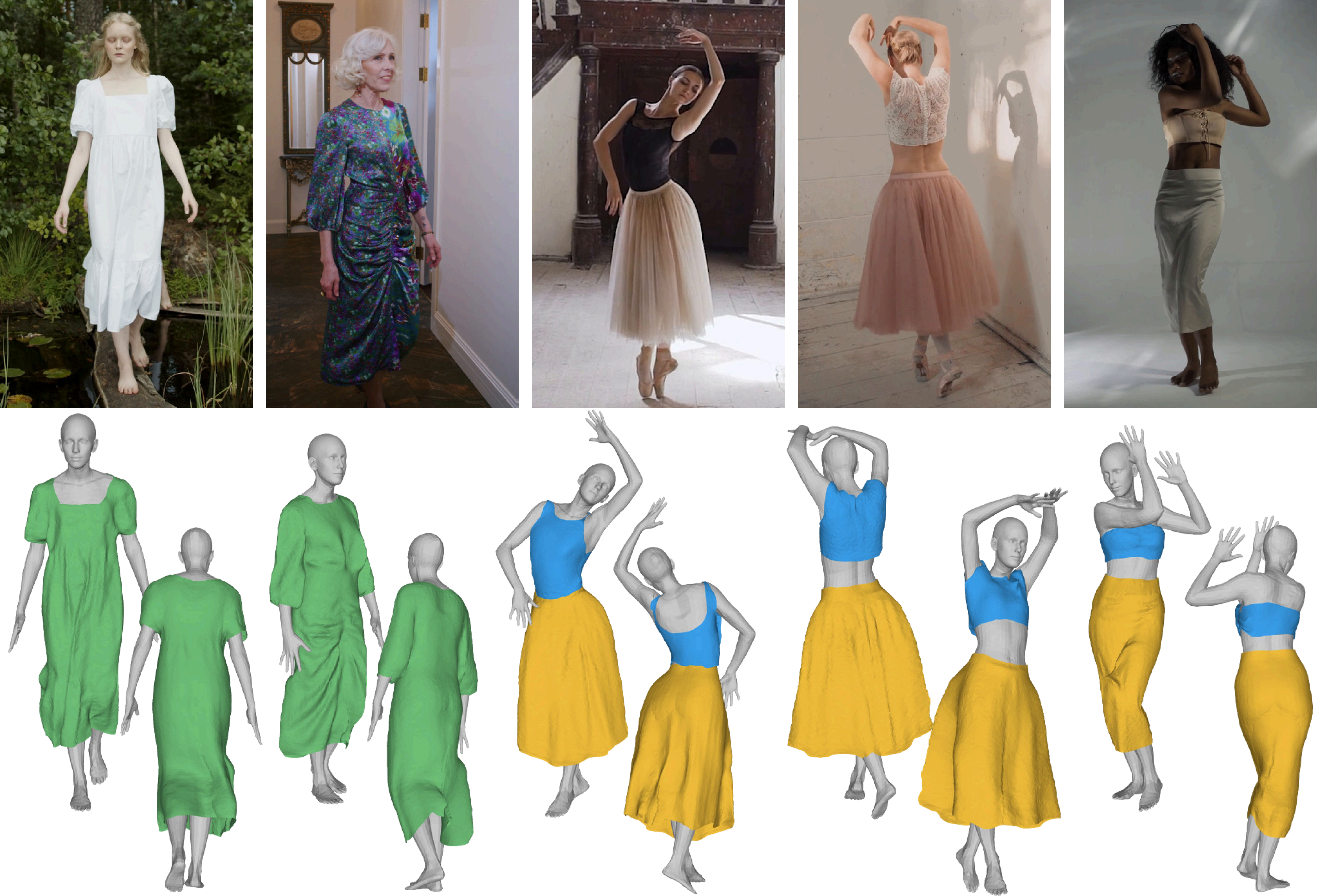}
    \vspace{-6mm}
    \caption{\textbf{Additional reconstructions on real videos.} One-piece dresses and two-piece outfits with varied designs and poses. Input frames (top) and front/back reconstructions (bottom).}
    \label{fig:deformation-self}
    \vspace{-3mm}
\end{figure}

\noindent \textbf{Quantitative Comparison on DefO-Garment.}
On four test sequences from \defg{}, \ours{} achieves the lowest CD and highest NC for most garments (Tab.~\ref{tab:compare_sota}).
DMap-Dynamic~\cite{You26b} performs better on T-shirt CD in Seq.~1 and trousers NC in Seq.~4, but these advantages appear only after post-optimization.
Before this optimization, its T-shirt CD is 8.13\,mm and trousers NC is 0.888, both worse than \ours{}.
At 35\,s/frame, \ours{} reduces runtime by 47.8\% over the fastest baseline, NGD (67\,s/frame), and is $12.8\times$ faster than post-optimized DMap-Dynamic (448\,s/frame).

\noindent \textbf{Canonical Shape Reconstruction on Real Videos.}
The canonical mesh's fidelity determines the quality of the entire sequence, since every frame is reconstructed as its deformation. We compare it against BCNet~\cite{Jiang20d} and the sewing-pattern-based methods ChatGarment~\cite{Bian25}, DressCode~\cite{dresscode}, and SewFormer~\cite{Liu23}, which recover a canonical garment from a single image. For DressCode, we condition generation on a text description of that image.
As shown in Fig.~\ref{fig:canonical-comp}, these baselines often distort garment proportions or omit parts that are poorly visible from one viewpoint.
With a flexible representation and complementary observations across frames, \ours{} recovers complete canonical garments that faithfully preserve the observed designs.

\noindent \textbf{Deformation Reconstruction.}
Fig.~\ref{fig:deformation-mix} compares garment reconstructions by DMap-Dynamic, NGD, and \ours{} on real and synthetic videos.
NGD exhibits visible body--garment intersections, with parts of the garment embedded in the body.
DMap-Dynamic reduces these artifacts but omits the hood and adds sleeves to sleeveless tops.
\ours{} better preserves these garment structures and local folds, with fewer visible body--garment intersections.
Fig.~\ref{fig:deformation-self} adds real examples of one-piece dresses and two-piece outfits, showing reconstructed dress draping and skirt folds across varied designs and poses.
Front and back views reveal completed garment surfaces beyond the input views.
Further visualizations are provided in Supplementary Material Sec.~\ref{sec:supp_deformation_results}.

\subsection{Ablation Study}
\label{subsec:ablation}

\begin{table}[t]
    \centering
    \caption{\textbf{Shared canonical geometry and deformation ablations on DefO-Garment.}
    All variants omit inference-time guidance.}
    \vspace{-2mm}
    \label{tab:abl_deformation}
    \small
    \setlength{\tabcolsep}{3pt}
    \renewcommand{\arraystretch}{1.08}
    \begin{tabular*}{\linewidth}{@{\extracolsep{\fill}}lrrr@{}}
        \toprule
        Variant & CD (mm)$\downarrow$ & NC$\uparrow$ & IoU$\uparrow$ \\
        \midrule
        Direct per-frame generation & 22.97 & 0.786 & 0.732 \\
        w/o partial displacement & 14.44 & 0.870 & 0.807 \\
        w/o surface association & 14.33 & 0.870 & 0.804 \\
        w/o posed body mesh & 15.68 & 0.852 & 0.761 \\
        Direct regression & 12.20 & 0.862 & 0.826 \\
        \midrule
        Full model (w/o inference guidance) & \textbf{10.39} & \textbf{0.881} & \textbf{0.855} \\
        \bottomrule
    \end{tabular*}
\end{table}

\begin{figure}[t]
    \centering
    \includegraphics[width=\linewidth]{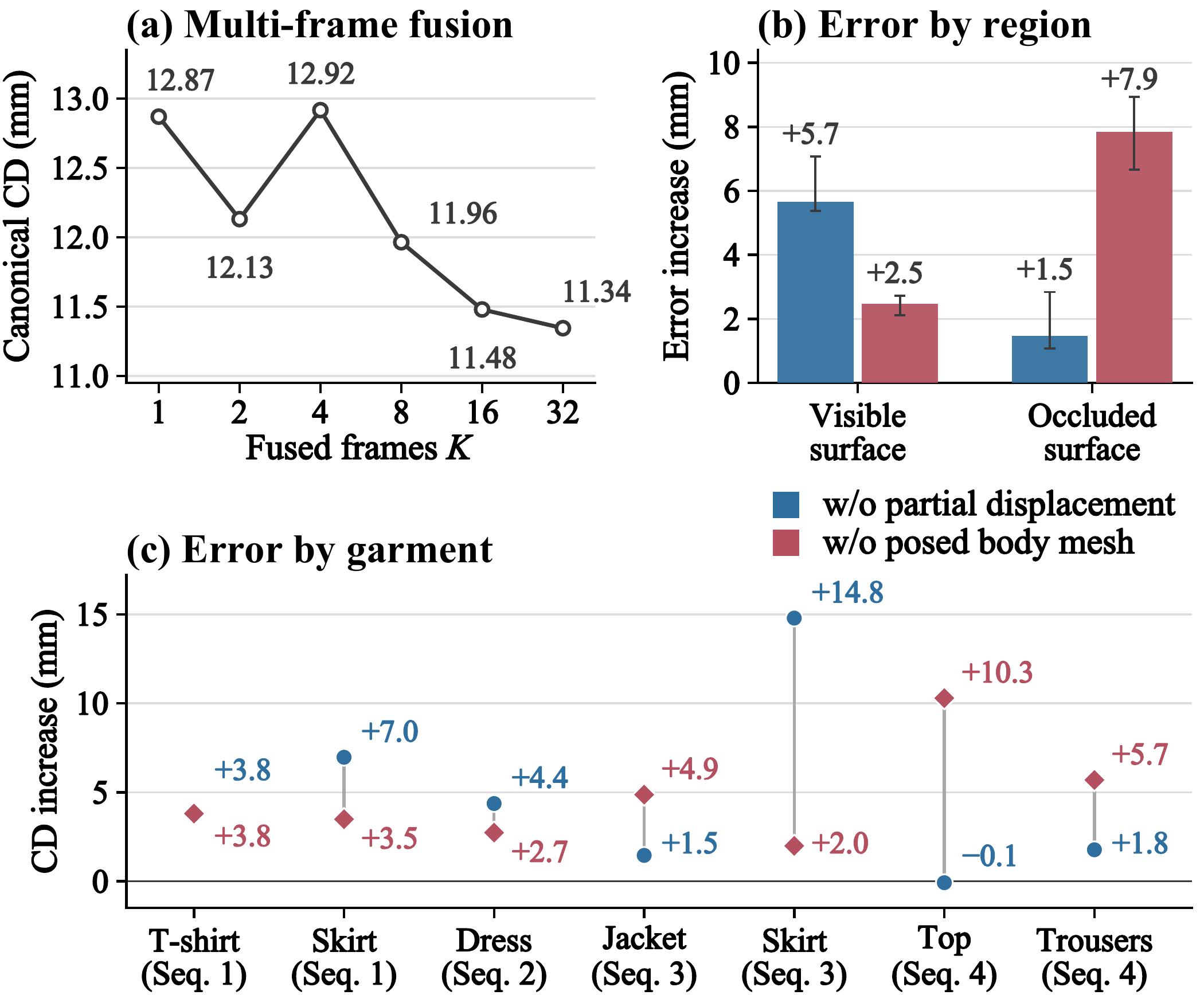}
    \caption{\textbf{Multi-frame fusion and deformation conditioning.}
    (a)~Canonical CD versus fused frame count $K$.
    (b,c)~Changes in visible/occluded surface error (b) and per-garment CD (c) without partial displacement input or posed-body conditioning.
    Positive values indicate higher errors than the full model.}
    \label{fig:abl_components}
    \vspace{-2mm}
\end{figure}

\noindent \textbf{Canonical Reconstruction.}
The first and last rows of Tab.~\ref{tab:abl_deformation} show that a shared canonical mesh improves CD, NC, and IoU over separate per-frame meshes.
In Fig.~\ref{fig:abl_components}(a), fusing eight frames yields lower canonical CD than one, with diminishing returns beyond eight. The performance drop at 4 frames may occur because the first two provide similar views, while the added frames introduce different views, making reconstruction harder. More frames gradually correct this imbalance and improve performance.

\noindent \textbf{Deformation Completion.}
Tab.~\ref{tab:abl_deformation} shows that both partial displacement estimates and posed-body conditioning improve reconstruction.
Fig.~\ref{fig:abl_components}(b,c) illustrates their complementary effects across surface regions and garments.
Removing partial estimates mainly harms visible geometry, while removing body conditioning especially increases occluded-region error.
Using coordinate predictions $\boldsymbol{c}_t(\boldsymbol{u})$ and depths $z_t(\boldsymbol{u})$ as pixel features without associating them with the canonical mesh $\mathbf{M}^{\mathrm{can}}$ reduces reconstruction accuracy.
Finally, training the same network to predict the displacement field $\mathbf{D}_t$ in a single forward pass yields worse results than the full deformation flow.

\begin{figure}[t]
    \centering
    \includegraphics[width=\linewidth]{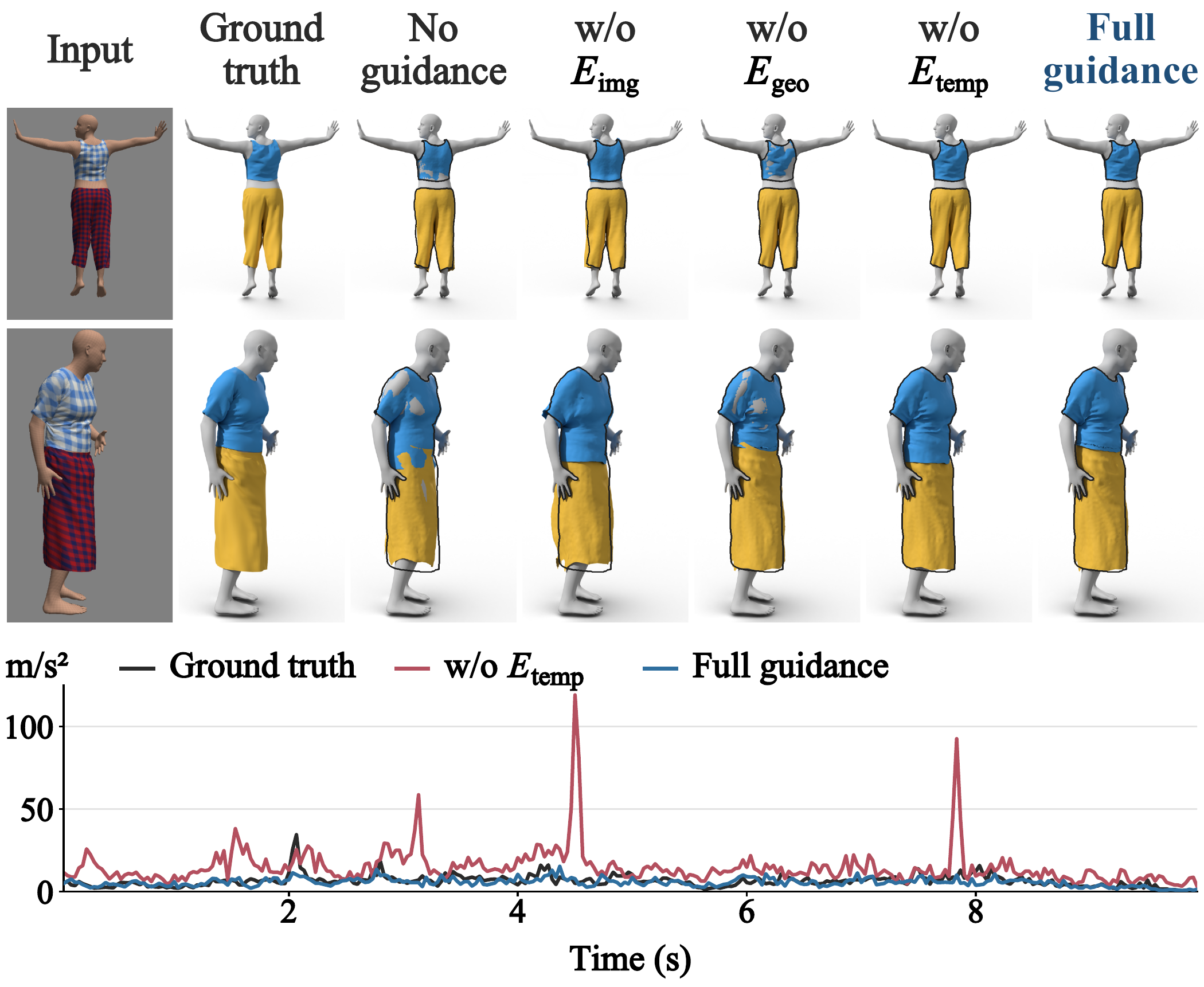}
    \caption{\textbf{Inference-time guidance.}
    The first two rows show reconstructions for DefO-Garment Seq.~4 and Seq.~1, respectively, with ground-truth silhouettes outlined in black.
    Bottom: mean acceleration magnitude over six tracked skirt points in Seq.~1.}
    \label{fig:abl_guidance}
    \vspace{-2mm}
\end{figure}

\noindent \textbf{Inference-Time Guidance.}
Fig.~\ref{fig:abl_guidance} isolates the roles of the guidance objectives during inference of the deformation flow.
Removing image guidance worsens silhouette alignment, removing geometric guidance permits body penetration, and removing temporal guidance $E_{\mathrm{temp}}$ produces pronounced acceleration spikes.

\section{Conclusion}
\label{sec:conclusion}

We presented \ours{}, a flow-matching framework that decouples canonical shape from deformation for monocular 4D garment reconstruction.
Its \emph{DefO-Voxel} representation supports template-free geometry with consistent mesh connectivity and vertex correspondence.
Multi-frame fusion and a pretrained shape prior recover the canonical surface, while pixel-to-surface constraints and guided deformation completion recover its motion.
We train these models on \emph{DefO-Garment}, our synthetic dataset of 4,522 outfit sequences and approximately 9.6M frames.
Experiments demonstrate accurate shape and deformation reconstruction with lower runtime.
We hope to inspire future work on reconstructing diverse garment designs and complex motion.

\clearpage
{\small
    \bibliographystyle{ieeenat_initials}
    \bibliography{references}
}

\clearpage
\clearpage
\flushbottom
\renewcommand{\thetable}{\Alph{table}}
\renewcommand{\theequation}{\Alph{equation}}
\renewcommand{\thefigure}{\Alph{figure}}
\renewcommand{\thesection}{\Alph{section}}
\renewcommand{\thesubsection}{\Alph{section}.\arabic{subsection}}
\renewcommand{\theHsection}{supp.\Alph{section}}
\renewcommand{\theHsubsection}{\theHsection.\arabic{subsection}}
\renewcommand{\theHfigure}{supp.\arabic{figure}}
\renewcommand{\theHtable}{supp.\arabic{table}}
\renewcommand{\theHequation}{supp.\arabic{equation}}
\setcounter{table}{0}
\setcounter{equation}{0}
\setcounter{figure}{0}
\setcounter{section}{0}
\setcounter{subsection}{0}
\patchcmd{\maketitlesupplementary}{Supplementary Material}{-- Supplementary Material --}{}{}
\maketitlesupplementary

\noindent This supplementary material provides dataset details, additional results and ablations, implementation details, and downstream applications.

\begingroup
\small
\setlength{\parskip}{2pt}
\newcommand{\suppcontentsline}[2]{\noindent\hyperref[#1]{#2}\nobreak\hfill\pageref*{#1}\par}
\noindent\textbf{Contents}\par
\suppcontentsline{sec:data-synthesis}{\textbf{A. DefO-Garment: Data Synthesis}}
\suppcontentsline{sec:supp_assets}{\quad A.1. Garment Assets and Motions}
\suppcontentsline{sec:supp_simulation}{\quad A.2. Simulation and Canonical Reference}
\suppcontentsline{sec:supp_dataset_supervision}{\quad A.3. Supervision and Dataset Partitions}
\suppcontentsline{sec:supp_deformation_results}{\textbf{B. Additional Reconstruction Results}}
\suppcontentsline{sec:supp_synthetic_results}{\quad B.1. Reconstruction on Synthetic Test Sequences}
\suppcontentsline{sec:supp_real_results}{\quad B.2. Reconstruction on Real Videos}
\suppcontentsline{sec:supp_ablation}{\textbf{C. Additional Ablation Study}}
\suppcontentsline{sec:supp_ablation_conditions}{\quad C.1. Shared Geometry and Conditioning}
\suppcontentsline{sec:supp_ablation_frames}{\quad C.2. Frame Selection}
\suppcontentsline{sec:supp_canonical_shape}{\textbf{D. Canonical Shape Reconstruction: Details}}
\suppcontentsline{sec:supp_frame_selection}{\quad D.1. Inference Frame Selection}
\suppcontentsline{sec:supp_fusion_architecture}{\quad D.2. Multi-Frame Fusion Network}
\suppcontentsline{sec:supp_fusion_training}{\quad D.3. Training the Fusion Network}
\suppcontentsline{sec:supp_shape_generation}{\quad D.4. Flow-Based Geometry Generation}
\suppcontentsline{sec:supp_deformation_reconstruction}{\textbf{E. Deformation Reconstruction: Details}}
\suppcontentsline{sec:supp_mapping}{\quad E.1. Pixel-to-Surface Mapping}
\suppcontentsline{sec:supp_deformation_architecture}{\quad E.2. Deformation Flow Network}
\suppcontentsline{sec:supp_deformation_training}{\quad E.3. Deformation Flow Training}
\suppcontentsline{sec:supp_guidance}{\quad E.4. Inference-Time Guidance}
\suppcontentsline{sec:supp_applications}{\textbf{F. Downstream Applications}}
\suppcontentsline{sec:supp_reanimation}{\quad F.1. Re-animation}
\suppcontentsline{sec:supp_texture}{\quad F.2. Texture Editing}
\suppcontentsline{sec:supp_limitations}{\textbf{G. Limitation and Future Work}}
\endgroup

\section{DefO-Garment: Data Synthesis}
\label{sec:data-synthesis}

\defg{} is a synthetic garment-motion dataset in which canonical and posed meshes share vertex correspondences.
These correspondences provide aligned supervision for canonical shape generation, pixel-to-surface mapping, and deformation reconstruction.
This section describes the garment assets and motions, their simulation, and the training, validation, and test partitions.

\begin{figure}[!t]
    \centering
    \includegraphics[width=\linewidth]{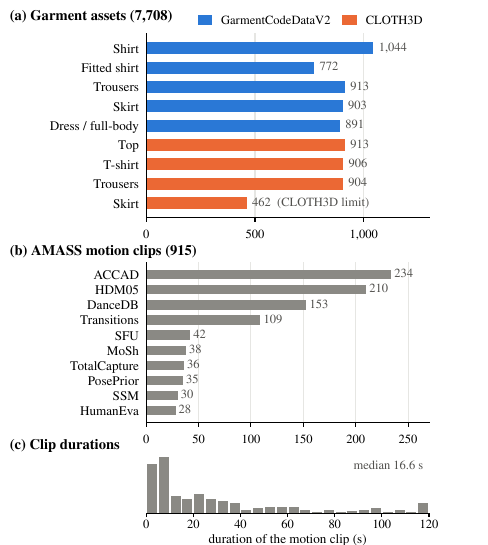}
    \caption{\textbf{Dataset composition.}
    (a)~Garment assets by category and source.
    (b)~Retained clips by AMASS source subset. Counts reflect source availability after technical filtering, without balancing across subsets (Tab.~\ref{tab:dataset-motions}).
    (c)~Motion durations excluding the settling, transition, and hold phases.}
    \label{fig:dataset_stats}
\end{figure}

\subsection{Garment Assets and Motions}
\label{sec:supp_assets}
We collect 7,708 garment assets: 4,523 designs from GarmentCodeDataV2~\cite{Korosteleva24} and 3,185 garments from CLOTH3D~\cite{Bertiche20}.
These assets include shirts, T-shirts, tops, trousers, skirts, and dresses with varied cuts, lengths, and silhouettes (Fig.~\ref{fig:dataset_stats}(a)).
Their 3D meshes serve directly as simulation inputs.
We animate a common gender-neutral SMPL~\cite{Loper15} body with 915 motion clips from ten AMASS~\cite{Mahmood19} subsets covering locomotion, dance, martial arts, and posture changes (Fig.~\ref{fig:dataset_stats}(b)).
Examples of this garment and motion diversity appear in Fig.~\ref{fig:dataset_gallery}, with the overall distribution in Fig.~\ref{fig:dataset_stats}.

\begin{table}[!t]
    \centering
    \footnotesize
    \setlength{\tabcolsep}{2.4pt}
    \newcommand{\suppmotioncontent}[1]{\parbox[t]{2.55cm}{\raggedright #1}}
    \begin{tabular*}{\linewidth}{@{\extracolsep{\fill}}lrrrl@{}}
        \toprule
        Subset & Clips & Minutes & Median & Content \\
        \midrule
        ACCAD        & 234\,/\,252 &  23.8 &  4.3\,s & \suppmotioncontent{walking, running, turning, martial arts, everyday actions} \\
        HDM05        & 210\,/\,215 & 138.8 & 34.8\,s & \suppmotioncontent{locomotion, kicks, punches, squats, sitting, grabbing, throwing} \\
        DanceDB      & 153\,/\,153 & 182.6 & 88.5\,s & \suppmotioncontent{folk, flamenco, Latin dances, and emotional improvisations} \\
        Transitions  & 109\,/\,110 &  15.0 &  8.2\,s & \suppmotioncontent{pairs of actions, e.g., an air kick and a long jump} \\
        SFU          &  42\,/\,44  &  13.9 & 14.3\,s & \suppmotioncontent{walking, jogging, jump rope, cha-cha, cartwheels} \\
        MoSh         &  38\,/\,77  &   8.0 & 10.5\,s & \suppmotioncontent{stretching, crouching, hopping, jumping jacks} \\
        TotalCapture &  36\,/\,37  &  40.5 & 60.6\,s & \suppmotioncontent{walking, acting, freestyle, range of motion} \\
        PosePrior    &  35\,/\,35  &  20.8 & 37.1\,s & \suppmotioncontent{joint-limit poses} \\
        SSM          &  30\,/\,30  &   1.9 &  2.7\,s & \suppmotioncontent{single-joint movements, hopping, punching} \\
        HumanEva     &  28\,/\,28  &   8.5 & 17.5\,s & \suppmotioncontent{walking, jogging, boxing, gestures, throwing and catching} \\
        \midrule
        Total        & 915\,/\,981 & 453.9 & 16.6\,s & \\
        \bottomrule
    \end{tabular*}
    \caption{\textbf{AMASS subsets in DefO-Garment.} Each row gives the number of retained clips relative to the subset total, their combined motion duration in minutes, median clip duration, and motion content. Truncation at 120\,s affects 35 DanceDB clips and one clip each from HDM05 and SFU.}
    \label{tab:dataset-motions}
\end{table}

\paragraph{Garment coverage.}
Each motion clip is paired with up to five outfits.
From GarmentCodeDataV2, we select a one-piece garment, an upper garment with trousers, and an upper garment with a skirt, alongside two pairs of upper and lower garments from CLOTH3D.
We balance the GarmentCodeDataV2 candidate pool across garment types, then use farthest-point sampling~\cite{Qi17b} over type and geometric measurements to cover varied lengths, widths, and silhouettes.
Outfit pairing requires supported waistbands and keeps part of each lower garment visible.
We select CLOTH3D garments similarly, but its smaller skirt collection requires some assets to be reused across motions.
All sequences that share an asset remain in the same dataset partition.

\paragraph{Motion selection.}
We use all eligible clips from the ten AMASS subsets in Tab.~\ref{tab:dataset-motions}, without further subsampling or balancing their clip counts.
Of the 981 available clips, we exclude 39 MoSh clips recorded at 100\,fps because they are incompatible with the chosen frame-decimation procedure.
Another 27 clips involve floor contact, which cannot be reproduced without a ground plane in the simulation.
This leaves 915 clips.
Motions longer than 120\,s are truncated.

The labels in Fig.~\ref{fig:dataset_stats}(b) identify source datasets, each of which can contain several action types.
Their unequal counts largely reflect the sizes of the source collections: ACCAD provides 252 clips, of which we retain 234, while HumanEva provides 28, all of which we retain.
Technical exclusions change their relative proportions, so the figure describes the retained clips within these ten subsets.
Clip counts also differ from temporal coverage.
ACCAD clips are short (median 4.3\,s) and account for only 5\% of the total motion duration, whereas DanceDB and HDM05 contribute 40\% and 31\%, respectively.

\paragraph{Motion coverage.}
We group clips by pelvis-height variation, joint articulation, and locomotion speed.
The groups comprise large vertical movements (37\%), fast and slow locomotion (18\% and 14\%), large joint articulation (14\%), arm-dominated motion (9\%), and nearly static poses (8\%).
We rotate garment types within these groups so that every garment subtype is paired with motions from all six groups.

\begin{figure*}[p]
    \begin{minipage}[b][\textheight][c]{\textwidth}
    \centering
    \includegraphics[width=\textwidth]{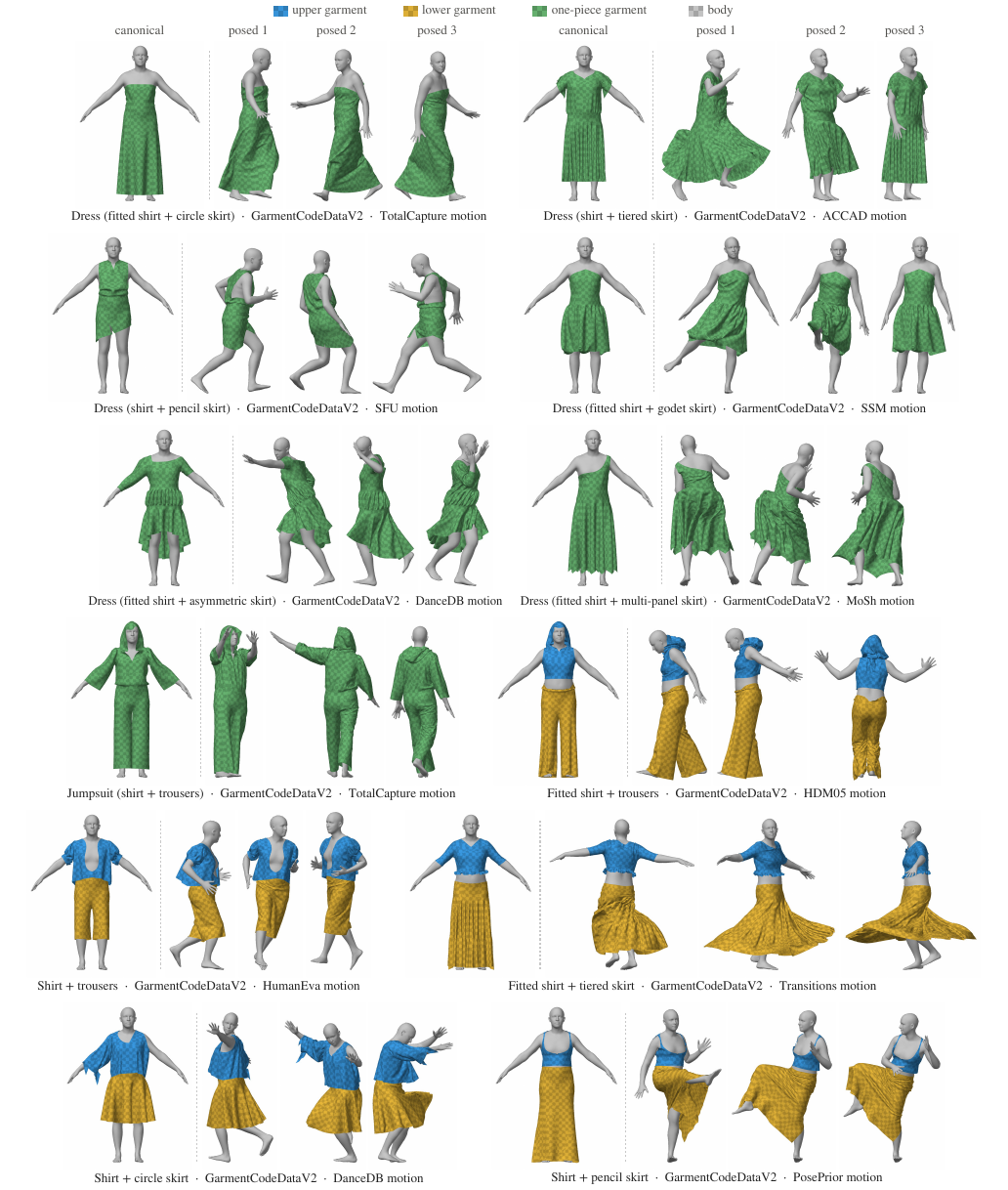}
    \caption{\textbf{DefO-Garment sequences.}
    Twenty-four training sequences span all garment categories in Fig.~\ref{fig:dataset_stats}(a) and all ten AMASS motion subsets.
    Each sequence shows the canonical garment and three posed frames at a common scale and ground level.
    A checkerboard attached to the canonical surface follows the fabric and reveals the vertex correspondence across frames.
    Continued on the next page.}
    \label{fig:dataset_gallery}
    \end{minipage}
\end{figure*}

\begin{figure*}[p]
    \ContinuedFloat
    \begin{minipage}[b][\textheight][c]{\textwidth}
    \centering
    \includegraphics[width=\textwidth]{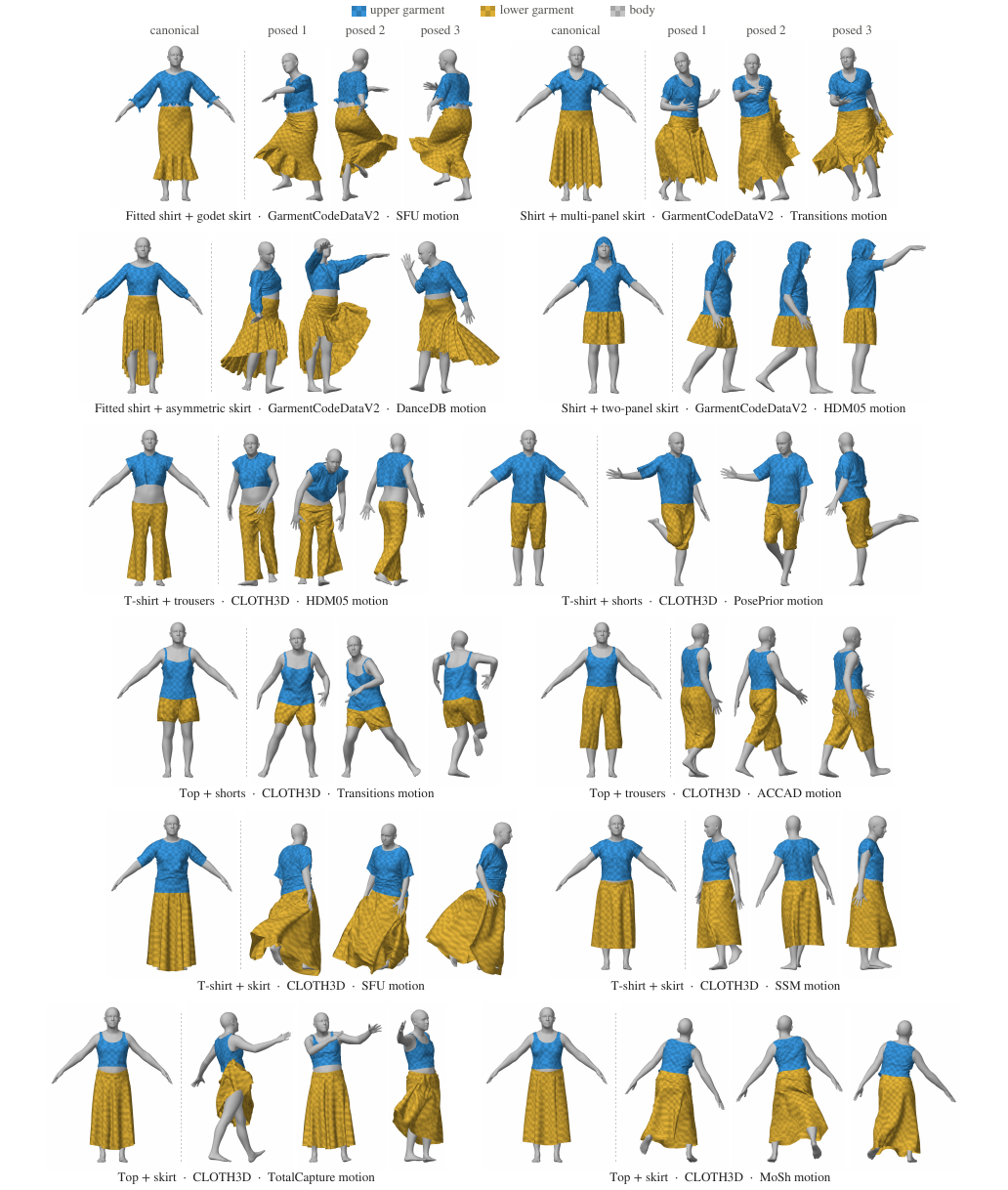}
    \caption[]{\textbf{DefO-Garment sequences (continued).}
    GarmentCodeDataV2 outfits with godet, multi-panel, asymmetric, and two-panel skirts occupy the first two rows, followed by CLOTH3D's four combinations of upper and lower garments.
    Labels give garment type, source, and AMASS subset. Each sequence uses a different motion clip.
    Examples span shorts to floor-length skirts, sleeveless to long-sleeved and hooded tops, and walking, dancing, and kicking.}
    \end{minipage}
\end{figure*}

\subsection{Simulation and Canonical Reference}
\label{sec:supp_simulation}

We simulate all garments in an outfit together in Marvelous Designer~2026.1~\cite{CLO26} at 60\,fps, using the Animation (Stable) solver with five simulation steps per frame.
Joint simulation accounts for body-garment and inter-garment interactions, while pinning support regions such as waistbands, shoulders, and straps to the body limits sliding.
GarmentCodeDataV2 meshes start from their original draped geometry.
We fit CLOTH3D meshes to the target body by anisotropic scaling and translation, then drape them from their source T-pose to the common A-pose.
This preparatory segment is removed during alignment.
We use one body shape and the fabric preset \texttt{V2\_Woven\_Plain\_1} throughout.

\begin{figure*}[tp]
    \centering
    \includegraphics[width=\textwidth]{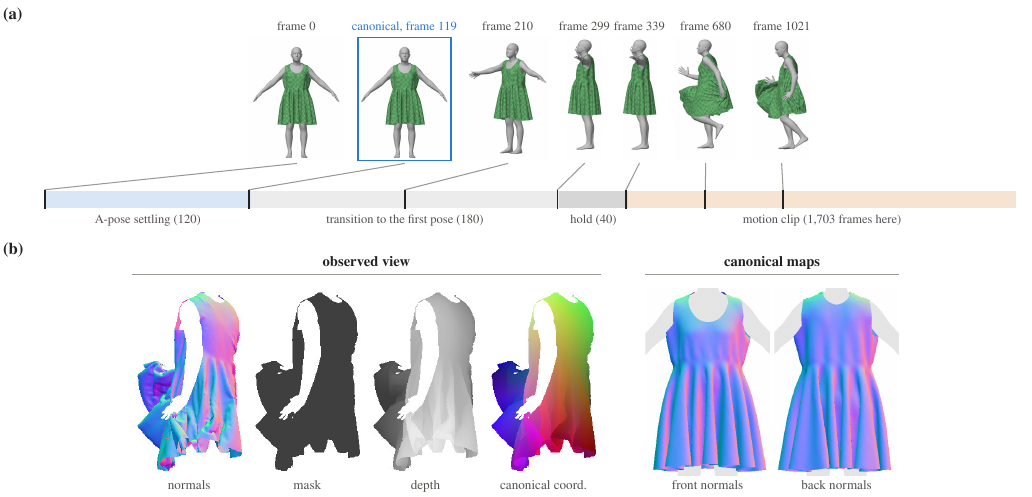}
    \caption{\textbf{Simulation timeline and per-frame supervision.}
    (a)~The last A-pose settling frame defines the canonical mesh (blue box).
    The body then transitions to the motion clip's first pose, holds it, and performs the clip.
    (b)~Observed-view normals and masks are network inputs. Depth and canonical coordinates at visible pixels supervise pixel-to-surface mapping, while front and back canonical normal maps supervise multi-frame fusion and shape generation.
    All renderings account for body occlusion (light gray in canonical views).
    Colors encode positions within the canonical garment's bounding box.}
    \label{fig:dataset_supervision}
\end{figure*}

\paragraph{Canonical reference.}
Each simulation begins with 120 frames of settling in the A-pose, followed by a 180-frame transition to the clip's first pose and a 40-frame hold before the motion begins (Fig.~\ref{fig:dataset_supervision}(a)).
The last settling frame defines the canonical mesh as the garment draped on the A-pose body.
Simulation preserves mesh connectivity and vertex identity, so every posed vertex corresponds to a canonical vertex (Fig.~\ref{fig:dataset_gallery}).
We convert these meshes into \defo{} meshes as described in Sec.~\ref{subsec:data_metric}, with displacement targets $\mathbf{D}_t=\mathbf{V}_t-\mathbf{V}^{\mathrm{can}}$ expressed in canonical space.
The canonical mesh is a draped reference rather than a stress-free rest shape.
Mesh topology may differ between garments. For a given garment, its canonical mesh and all posed meshes share the same vertex indexing and face connectivity, while vertex positions vary over time.

\begin{table}[!t]
    \centering
    \small
    \setlength{\tabcolsep}{15pt}
    \begin{tabular}{@{}lrrr@{}}
        \toprule
        Partition & \shortstack{Outfit\\sequences} &
        \shortstack{Garment--\\motion pairs} & \shortstack{Motion\\clips} \\
        \midrule
        Training   & 4,165 & 7,511 & 842 \\
        Validation &   200 &   360 &  41 \\
        Test       &   157 &   283 &  32 \\
        \midrule
        Total      & 4,522 & 8,154 & 915 \\
        \bottomrule
    \end{tabular}
    \vspace{-2mm}
    \caption{\textbf{Partitions of DefO-Garment.} Garment assets and source motion clips are disjoint across the partitions.}
    \label{tab:dataset-splits}
\end{table}

\subsection{Supervision and Dataset Partitions}
\label{sec:supp_dataset_supervision}

\paragraph{Processing and supervision.}
We synchronize the simulated outfits with the body animation and separate them into individual garments without changing their connectivity.
We check temporal alignment and mesh validity, and exclude sequences with severe stretching based on geometric criteria.
Geometry is stored in metric units and normalized in pelvis-relative coordinates for learning, with canonical and posed positions in the same coordinate system and scale.
For each frame, we render garment and body normals, masks, depth, and per-pixel 3D positions on the canonical garment surface, retaining the camera parameters and accounting for body occlusion (Fig.~\ref{fig:dataset_supervision}(b)).
Observed normals and masks provide image evidence, while depth and canonical coordinates at visible garment pixels supervise the pixel-to-surface mapping.
Front and back renderings of the canonical garment supervise the canonical normal maps.
For canonical reconstruction, we build the training observation pool by sampling every tenth frame from the motion segment, excluding the settling, pose-transition, and initial-pose hold phases.
These frames provide posed observations for training the fusion network to predict canonical normal maps.
We also retain the full simulated garment mesh sequences at 60\,fps, storing the 3D position of every vertex in each frame.
Vertex identities and mesh connectivity remain consistent across frames, allowing us to track each vertex over time and compute its displacement from its canonical position for deformation modeling.

\begin{figure*}[!t]
    \centering
    \includegraphics[width=0.98\textwidth,height=0.82\textheight,keepaspectratio]{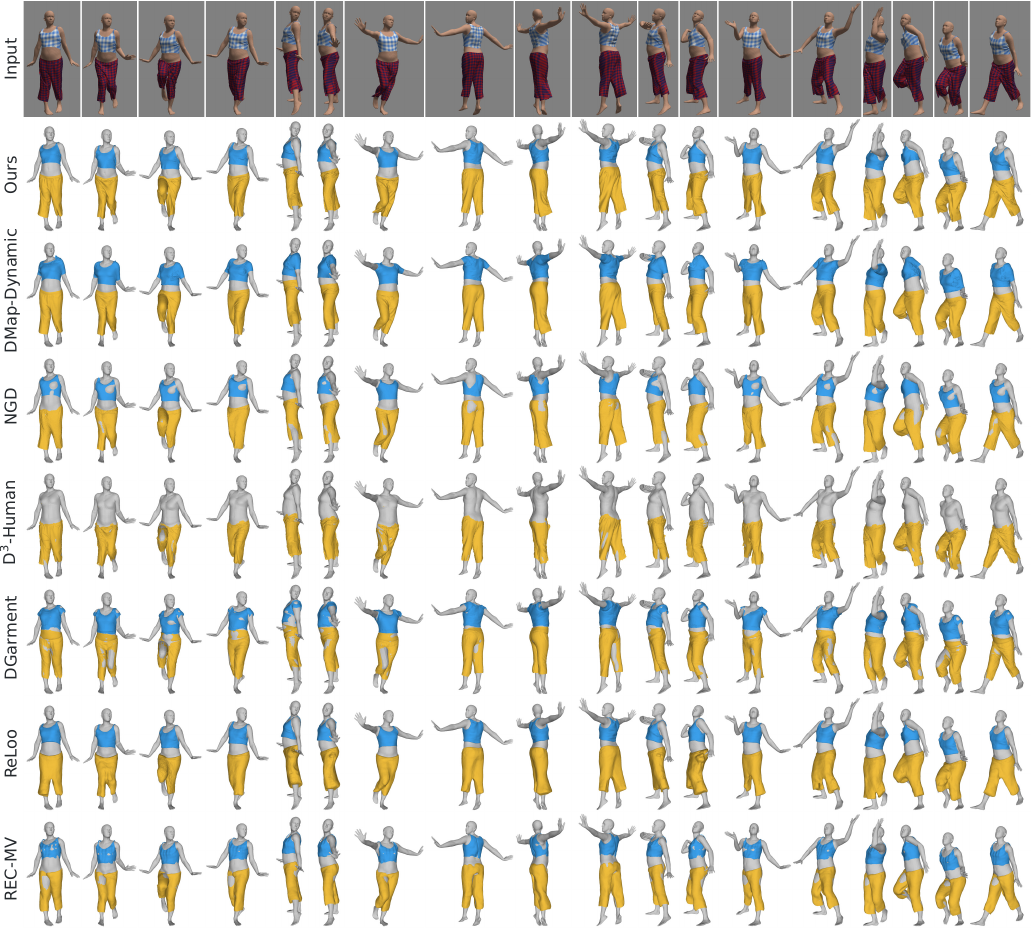}
    \caption{\textbf{Deformation reconstruction on Seq.~4.} A top and trousers reconstructed across selected frames. Each column shows an input frame and the corresponding reconstructions from the compared methods. \emph{Please zoom in for better visualization.}}
    \label{fig:deformation-benchmark-w4}
\end{figure*}

\paragraph{Scale and partitions.}
We exclude 49 failed simulations and four outfit sequences that would introduce shared garment assets or source motion clips across the training, validation, and test sets.
This leaves 4,522 outfit sequences and 8,154 garment-motion pairs.
An outfit sequence is one simulation of a one-piece garment or an upper--lower garment pair, while a garment-motion pair follows one garment through that simulation.
The dataset contains approximately 9.6M outfit frames, equivalent to 44.6 hours at 60\,fps, including the settling and transition phases.
We count each frame once per outfit, regardless of the number of garments.
The median motion clip lasts 16.6\,s (Fig.~\ref{fig:dataset_stats}(c)).
Before splitting, we group sequences that share a garment asset or motion clip so neither identity crosses the training, validation, and test partitions.
The three partitions cover the entire dataset (Tab.~\ref{tab:dataset-splits}).

\section{Additional Reconstruction Results}
\label{sec:supp_deformation_results}

We complement the comparisons in Sec.~\ref{subsec:comp_sota} with additional visual comparisons on the synthetic test sequences and real videos.

\begin{figure*}[!t]
    \centering
    \includegraphics[width=\textwidth,height=0.82\textheight,keepaspectratio]{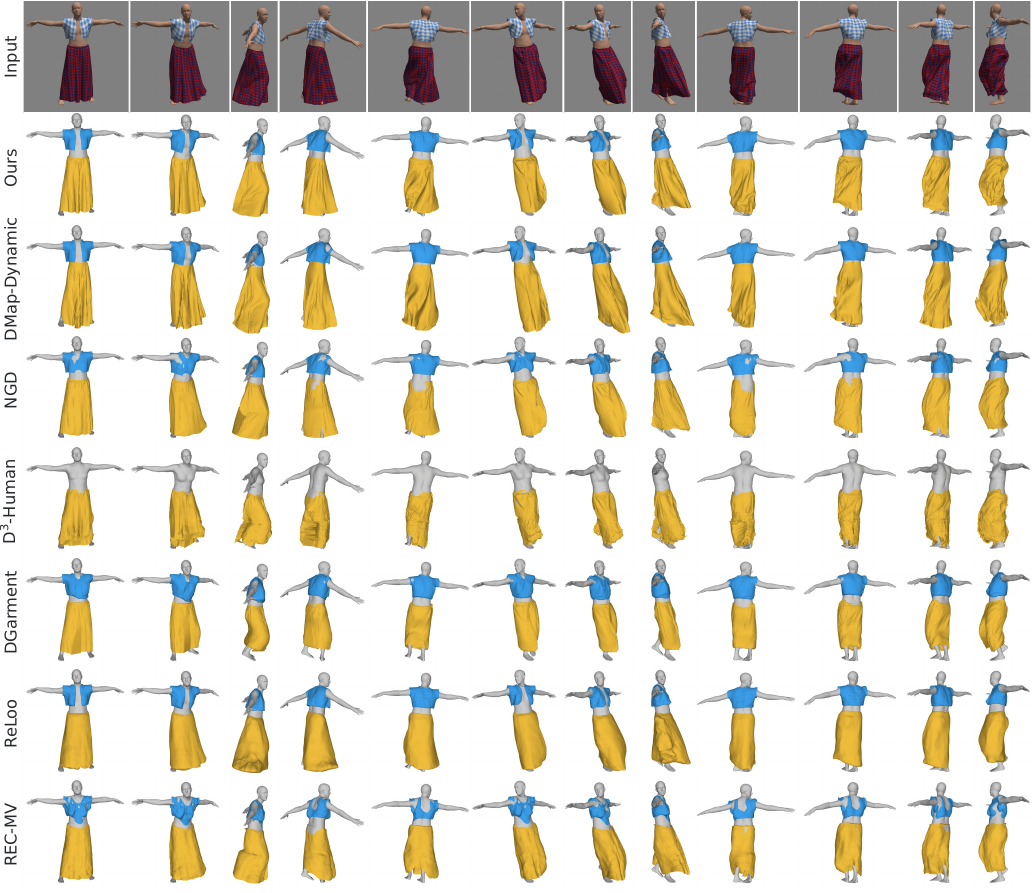}
    \caption{\textbf{Deformation reconstruction on Seq.~3.} A jacket and skirt reconstructed across selected frames. Each column shows an input frame and the corresponding reconstructions from the compared methods. \emph{Please zoom in for better visualization.}}
    \label{fig:deformation-benchmark-w3}
\end{figure*}

\subsection{Reconstruction on Synthetic Test Sequences}
\label{sec:supp_synthetic_results}

We compare a top and trousers in Fig.~\ref{fig:deformation-benchmark-w4} and a jacket and skirt in Fig.~\ref{fig:deformation-benchmark-w3} across selected frames of the held-out sequences.
Several baselines alter the intrinsic garment shape: DMap-Dynamic~\cite{You26b} and DGarment~\cite{Li23d} introduce short sleeves on the sleeveless top in Seq.~4, while DGarment closes the jacket's front opening in Seq.~3.
ReLoo~\cite{Guo24a} produces smoother trousers and skirts with fewer local folds, whereas the skirt reconstructed by D$^3$-Human~\cite{Chen25a} exhibits excessive crumpling and an irregular hem.
REC-MV~\cite{Qiu23a} and NGD~\cite{Dasgupta25} show visible body penetration through the fabric, with similar artifacts in some DGarment frames.
\ours{} better preserves the sleeveless top and open jacket, recovers pose-dependent folds around the knees and along the skirt, and shows fewer visible body-garment intersections across the displayed poses.

\subsection{Reconstruction on Real Videos}
\label{sec:supp_real_results}

\begin{figure*}[!t]
    \centering
    \includegraphics[width=\textwidth]{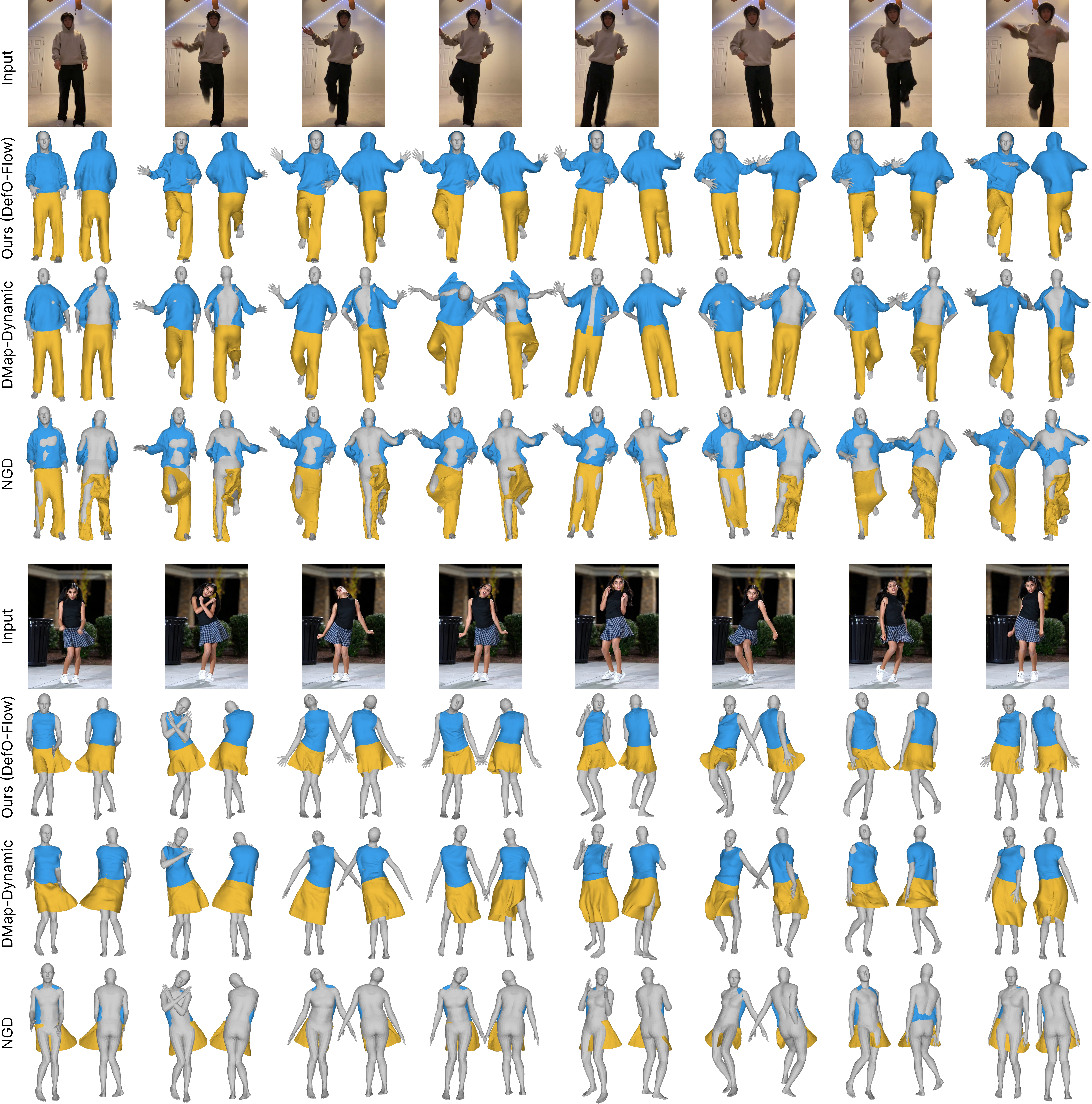}
    \caption{\textbf{Deformation reconstruction on real videos.} Compared with DMap-Dynamic and NGD, \ours{} better preserves garment structure and local folds while alleviating body-garment intersections. Each input frame is paired with front and back views of the reconstructed garments.}
    \label{fig:deformation-comp}
\end{figure*}

Fig.~\ref{fig:deformation-comp} compares \ours{} with DMap-Dynamic and NGD on real videos.
Across these examples, \ours{} better preserves garment structure and local folds while alleviating body-garment intersections.

\begin{figure*}[p]
    \centering
    \includegraphics[width=\textwidth,page=1]{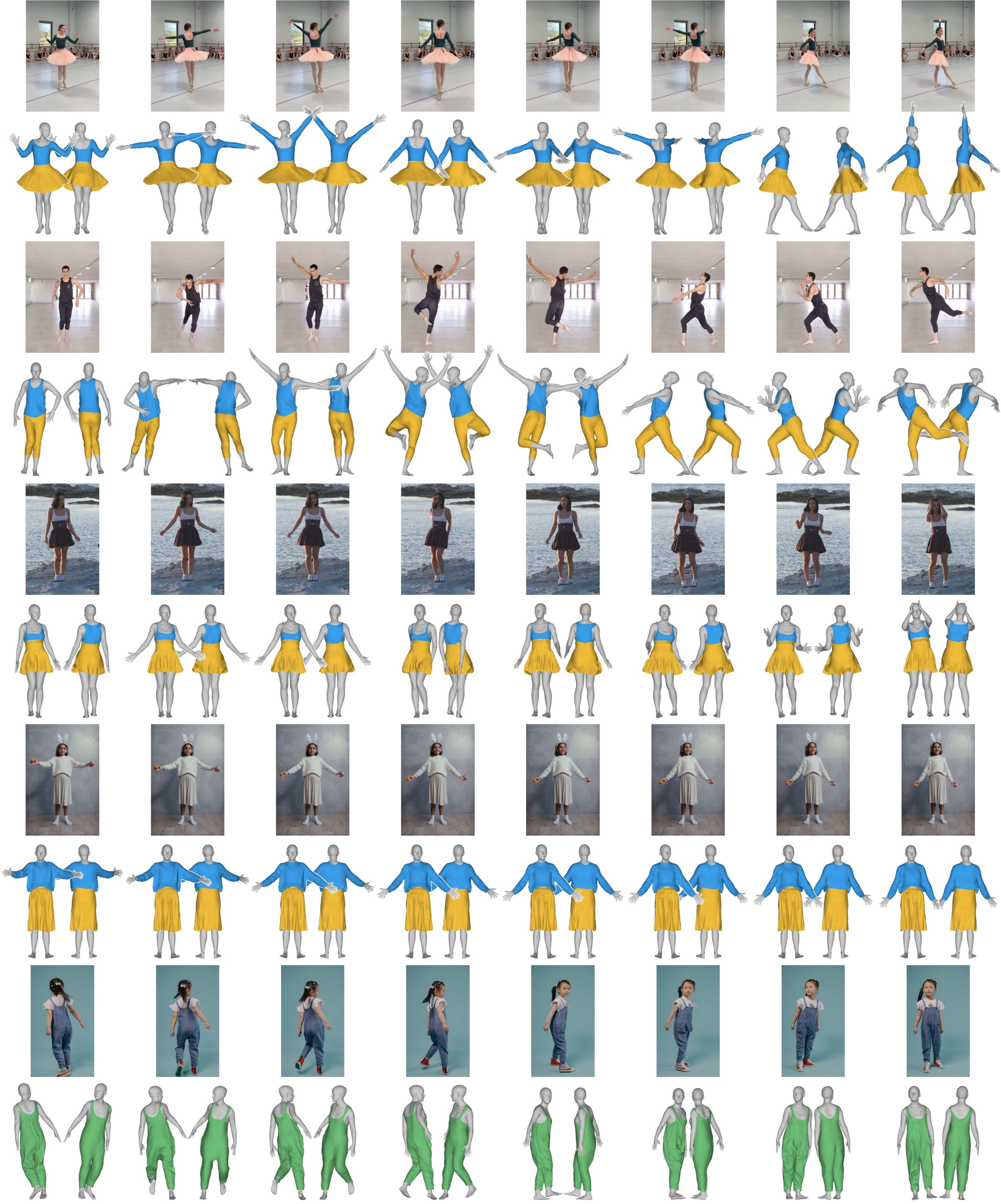}
    \caption{\textbf{Additional reconstruction results on real videos.} \ours{} preserves garment structure and recovers changing folds across diverse garments and motions. Each input frame is paired with front and back views of the reconstructed garments.}
    \label{fig:supp_real_1}
\end{figure*}

\begin{figure*}[p]
    \centering
    \includegraphics[width=\textwidth]{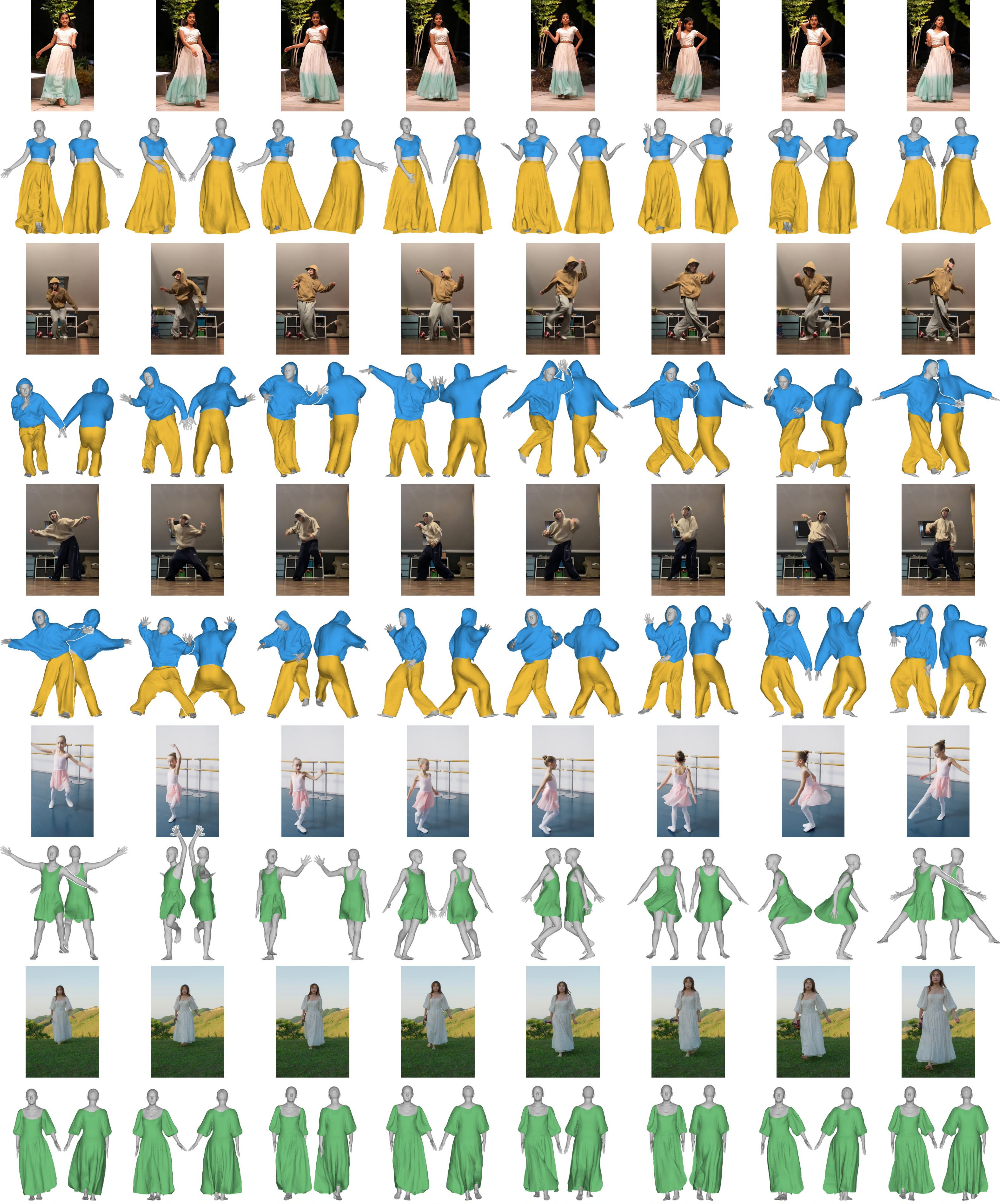}
    \caption{\textbf{Additional reconstruction results on real videos.} \ours{} preserves garment structure and recovers changing folds across diverse garments and motions. Each input frame is paired with front and back views of the reconstructed garments.}
    \label{fig:supp_real_4}
\end{figure*}

We also reconstruct garments from a broader set of real videos, with results shown in Figs.~\ref{fig:supp_real_1}--\ref{fig:supp_real_4}.
These sequences span loose dresses, layered outfits, turns, and large limb movements.
Our reconstructions preserve garment structure and recover changing folds across complex designs and challenging poses, with front and back views showing completed surfaces beyond the input view.

Separating intrinsic garment shape from time-varying deformation lets each flow focus on its task.
The shape flow recovers a complete canonical garment from complementary observations, while the deformation flow reconstructs its motion on the shared mesh.
Complementing this separation, inference-time guidance aligns the reconstructions with image evidence and promotes plausible geometry and temporal coherence.
Together, these mechanisms help our method generalize to a broader range of real-world scenarios.

\begin{figure*}[p]
    \centering
    \includegraphics[width=\textwidth,page=2]{figures/supp/supp_deform_self_123.pdf}
    \caption{\textbf{Additional reconstruction results on real videos.} \ours{} preserves garment structure and recovers changing folds across diverse garments and motions. Each input frame is paired with front and back views of the reconstructed garments.}
    \label{fig:supp_real_2}
\end{figure*}

\begin{figure*}[p]
    \centering
    \includegraphics[width=\textwidth,page=3]{figures/supp/supp_deform_self_123.pdf}
    \caption{\textbf{Additional reconstruction results on real videos.} \ours{} preserves garment structure and recovers changing folds across diverse garments and motions. Each input frame is paired with front and back views of the reconstructed garments.}
    \label{fig:supp_real_3}
\end{figure*}

\clearpage

\twocolumn[{
    \begin{minipage}{\textwidth}
    \centering
    \captionsetup{type=figure}
    \includegraphics[width=\textwidth]{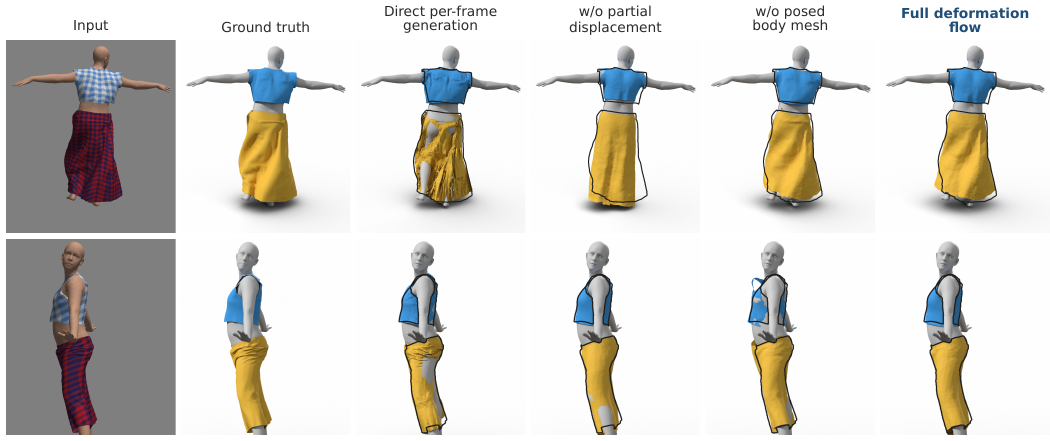}
    \caption{\textbf{Deformation ablation without inference-time guidance.}
    A jacket and skirt from Seq.~3 (top) and a top and trousers from Seq.~4 (bottom), with ground-truth silhouettes outlined in black in the input view.
    Direct per-frame generation produces incomplete surfaces.
    Removing partial displacement input impairs deformation recovery, while removing body conditioning allows garment surfaces to penetrate the body.}
    \label{fig:abl_deformation}
    \end{minipage}
    \par\vspace{\dbltextfloatsep}
}]

\section{Additional Ablation Study}
\label{sec:supp_ablation}

\subsection{Shared Geometry and Conditioning}
\label{sec:supp_ablation_conditions}

\paragraph{Shared geometry and deformation conditions.}
Fig.~\ref{fig:abl_deformation} illustrates the roles of shared canonical geometry and the two deformation conditions.
Our deformation flow updates vertex positions on a shared canonical mesh, preserving its connectivity and vertex identities across frames.
Direct per-frame generation reconstructs each surface independently and can produce fragmented or incomplete garments.
Partial displacement estimates relate the canonical surface to its observed positions in the visible regions of each frame.
Without these estimates, the reconstructed silhouettes deviate from the observed garment shape.
The posed body mesh provides the body's current geometry, helping the flow account for the space occupied by the body.
Removing this condition leads to visible body-garment intersections.
The accuracy drops in Tab.~\ref{tab:abl_deformation} further support the importance of shared geometry and both conditions.

\subsection{Frame Selection}
\label{sec:supp_ablation_frames}

\begin{figure*}[!t]
    \centering
    \includegraphics[width=\textwidth]{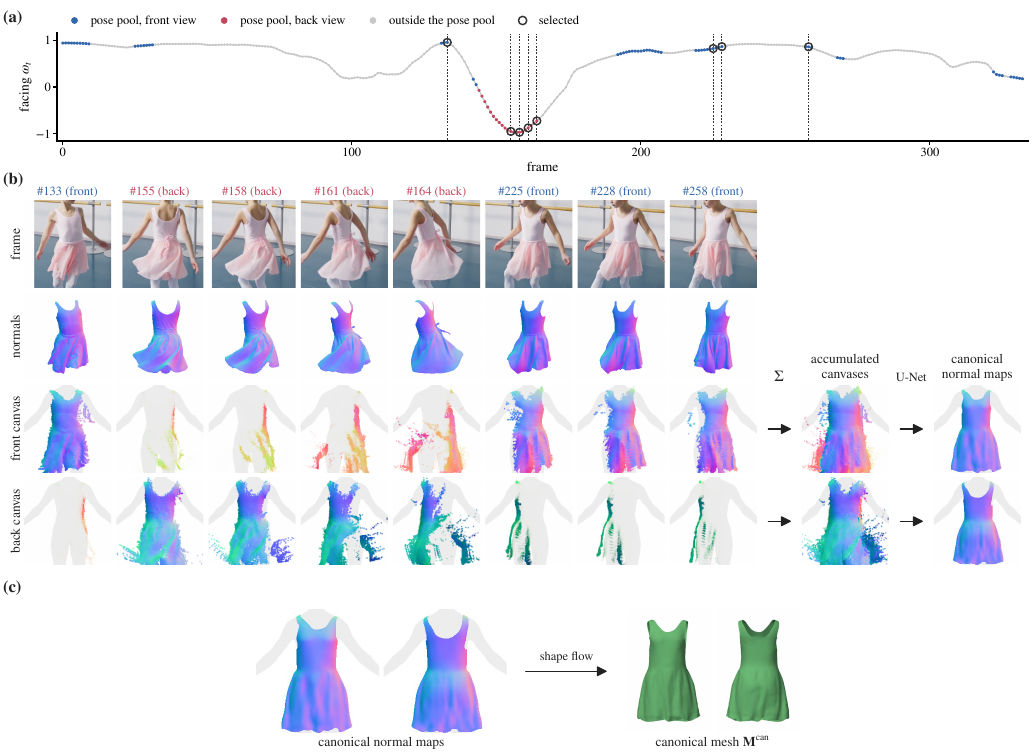}
    \caption{\textbf{Canonical shape reconstruction on a real video.}
    (a)~Frame selection: front views have $\omega_t\approx1$ and back views $\omega_t\approx-1$. Frames outside the pose pool are light gray.
    (b)~Multi-frame fusion: unposed normals from the selected frames are accumulated on the front and back canvases according to their canonical orientations. The accumulated canvases are decoded into complete canonical normal maps, including regions unseen in any frame.
    (c)~Shape generation: the front and back canonical normal maps condition the shape flows to generate $\mathbf{M}^{\mathrm{can}}$, shown from front and back.}
    \label{fig:supp_canonical_walkthrough}
\end{figure*}

\paragraph{Role of selected frames.}
Frame selection supplies observations to the multi-frame fusion network in the canonical shape reconstruction branch.
For each garment, we select up to $K$ frames from the input video and fuse their garment normal maps into front and back canonical normal maps, which condition the generation of its canonical mesh (Fig.~\ref{fig:supp_canonical_walkthrough}).
The frame-count ablation in Fig.~\ref{fig:abl_components}(a) shows improved canonical reconstruction with multi-frame fusion and diminishing gains at larger frame counts.

\begin{table}[!htbp]
    \centering
    \caption{\textbf{Frame selection for canonical shape reconstruction.}
    All strategies use exactly $K=8$ frames per evaluated sequence.
    $\Delta$CD is the increase over Ours.
    Random sampling reports the mean over three seeds, with the minimum and maximum in parentheses.}
    \label{tab:supp_frame_selection}
    \small
    \vspace{-2mm}
    \setlength{\tabcolsep}{3pt}
    \renewcommand{\arraystretch}{1.08}
    \begin{tabular*}{\linewidth}{@{\extracolsep{\fill}}lrr@{}}
        \toprule
        Strategy & CD (mm) $\downarrow$ & $\Delta$CD (mm) \\
        \midrule
        Ours & \textbf{11.96} & -- \\
        Random & 13.18 (12.65--14.01) & $+1.22$ \\
        Uniform & 13.27 & $+1.31$ \\
        Lowest score & 15.20 & $+3.24$ \\
        \bottomrule
    \end{tabular*}
\end{table}

\paragraph{Selection strategy.}
We compare our selection rule (Sec.~\ref{sec:supp_frame_selection}) with random, uniform, and lowest-score selection, using exactly $K=8$ input frames per sequence for every strategy.
Uniform sampling divides the input sequence into $K$ equal temporal segments and selects the center frame of each segment.
Random sampling draws $K$ distinct frames uniformly without replacement.
We repeat random sampling with three seeds and report the mean canonical CD and the minimum and maximum across the three runs.
Our selection rule yields the lowest canonical CD (Tab.~\ref{tab:supp_frame_selection}).
Random and uniform sampling increase canonical CD by 1.22 and 1.31\,mm, respectively.
Ours also achieves lower CD than each of the three random runs, while selecting the lowest-scoring frames produces the largest error increase of 3.24\,mm.
These results support prioritizing clear, complementary garment observations when reconstructing the shared canonical mesh.

\section{Canonical Shape Reconstruction: Details}
\label{sec:supp_canonical_shape}

The shape branch reconstructs the canonical mesh $\mathbf{M}^{\mathrm{can}}$ once per garment, before per-frame deformation reconstruction.
It selects a few informative frames (Sec.~\ref{sec:supp_frame_selection}) and fuses their normal maps into canonical normal maps (Secs.~\ref{sec:supp_fusion_architecture} and~\ref{sec:supp_fusion_training}).
These maps condition canonical mesh generation (Sec.~\ref{sec:supp_shape_generation}), as illustrated in Fig.~\ref{fig:supp_canonical_walkthrough}.

\subsection{Inference Frame Selection}
\label{sec:supp_frame_selection}

We select up to $K$ frames independently for each garment, considering only frames with a body estimate and a non-empty garment mask.
Fusion places observations relative to the A-pose body, so frames with similar articulation provide more reliable initial correspondences.
For pose comparison in pelvis-relative coordinates, we remove global body orientation with the rotation $\mathbf{R}_t$ that best aligns the posed vertices $\boldsymbol b_{t,i}$ with the canonical body vertices $\boldsymbol b^{\mathrm{can}}_i$.
After alignment, we measure the remaining articulation over the body region $\mathcal{V}_g$ covered by garment $g$:
\begin{equation}
d_t=\frac{1}{|\mathcal{V}_g|}\sum_{i\in\mathcal{V}_g}\bigl\|\mathbf{R}_t\boldsymbol b_{t,i}-\boldsymbol b^{\mathrm{can}}_i\bigr\|_2 .
\label{eq:supp_pose_distance}
\end{equation}

\begin{figure*}[!t]
    \centering
    \includegraphics[width=\textwidth]{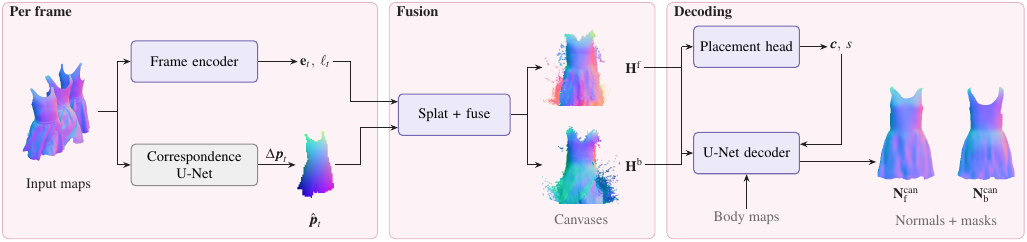}
    \caption{\textbf{Multi-frame fusion network.} Each selected frame is encoded independently into features and confidences. A correspondence U-Net refines each pixel's body-driven canonical location, where its features are splatted onto the front or back canvas. Confidence-weighted averaging across frames yields fixed-size canvases for any number of frames. A placement head predicts the garment's framing, which a U-Net uses to decode the canvases into canonical normal maps and masks.}
    \label{fig:supp_fusion_network}
\end{figure*}

Frame quality combines viewing direction, occlusion, and visible area.
The facing value $\omega_t\in[-1,1]$ is the cosine between the body's forward direction, obtained by rotating the canonical forward axis back with $\mathbf{R}_t^\top$, and the direction toward the camera, both expressed in the same pelvis-relative coordinate system.
Front and back views have $\omega_t\approx1$ and $\omega_t\approx-1$, respectively.
The occlusion score $o_t$ measures the fraction of the torso and upper arms covered by forearms and hands in the rendered body; for lower garments, it instead measures the deficit in mask area relative to a reference area over the video.
The visible area $a_t$ is the normalized mask area.
We replace these cues by their normalized ranks among all frames, $r^{\mathrm{view}}_t$, $r^{\mathrm{occ}}_t$, and $r^{\mathrm{area}}_t\in[0,1]$, favoring large $|\omega_t|$, little occlusion, and large area.
Their average defines the quality score
\begin{equation}
\bar r_t=\tfrac{1}{3}\bigl(r^{\mathrm{view}}_t+r^{\mathrm{occ}}_t+r^{\mathrm{area}}_t\bigr).
\label{eq:supp_frame_quality}
\end{equation}
We greedily select frames in decreasing order of $\bar r_t$ from a pool with low pose distance $d_t$, enforcing temporal spacing and prioritizing available back views for complementary coverage.
We progressively relax the pose restriction if too few frames are selected.
When fewer than $K$ eligible frames exist, we use them all; otherwise, temporal spacing may limit the selection to fewer than $K$.

In practice, we use the 90th-percentile mask area as the lower-garment reference, relax the pose-distance cutoff from the 25th to the 50th percentile and then admit all frames, require a three-frame separation, and prioritize up to two back views with $\omega_t\le-0.5$.
Tab.~\ref{tab:supp_frame_selection} shows that this selection rule improves canonical shape accuracy over random, uniform, and lowest-score selection.

\subsection{Multi-Frame Fusion Network}
\label{sec:supp_fusion_architecture}

The fusion network maps the selected observations to the front and back canonical normal maps $\mathbf{N}^{\mathrm{can}}_{\mathrm{f}}$ and $\mathbf{N}^{\mathrm{can}}_{\mathrm{b}}$ and the corresponding garment masks, as shown in Fig.~\ref{fig:supp_fusion_network}.

\paragraph{Per-frame encoding.}
Each selected frame is cropped around the garment.
The input combines the normals $\mathbf{N}_t$ and mask $\mathbf{S}_t$ with maps derived from the posed body $\mathbf{B}_t$.
Rasterizing $\mathbf{B}_t$ gives each pixel a corresponding point on the canonical A-pose body and a local rotation between the posed and canonical body surfaces.
Applying this rotation approximately expresses the observed normals in the canonical pose. We refer to these as unposed normals.
A convolutional frame encoder maps the input to per-pixel features $\mathbf{e}_t(\boldsymbol u)$ and confidence logits $\ell_t(\boldsymbol u)$ at a reduced resolution.
In parallel, we estimate the canonical 3D location of each pixel,
\begin{equation}
\hat{\boldsymbol p}_t(\boldsymbol u)=\boldsymbol p^{\mathrm{body}}_t(\boldsymbol u)+\Delta\boldsymbol p_t(\boldsymbol u),
\label{eq:supp_canonical_location}
\end{equation}
where $\boldsymbol p^{\mathrm{body}}_t(\boldsymbol u)$ is the rasterized canonical body point, extended beyond the body silhouette from neighboring pixels.
A correspondence U-Net predicts the bounded offset $\Delta\boldsymbol p_t(\boldsymbol u)$ to account for garment regions that do not follow the body, such as a flared skirt.

\paragraph{Canvas accumulation.}
The front and back canvases are fixed 2D grids spanning the A-pose body in the $(x,y)$ plane of canonical space.
Each feature is assigned softly to the front or back canvas using weights $\beta^{\mathrm{f}}_t(\boldsymbol u)$ and $\beta^{\mathrm{b}}_t(\boldsymbol u)=1-\beta^{\mathrm{f}}_t(\boldsymbol u)$, according to whether its unposed normal faces forward or backward.
We bilinearly splat the feature at the planar coordinates of $\hat{\boldsymbol p}_t(\boldsymbol u)$.
At supported locations $\boldsymbol\xi$ of canvas $v\in\{\mathrm f,\mathrm b\}$, we store the confidence-weighted average over all frames:
\begin{equation}
\mathbf{H}^{v}(\boldsymbol\xi)=\frac{\sum_{t,\boldsymbol u}w^{v}_t(\boldsymbol u,\boldsymbol\xi)\,\mathbf{e}_t(\boldsymbol u)}{\sum_{t,\boldsymbol u}w^{v}_t(\boldsymbol u,\boldsymbol\xi)}.
\label{eq:supp_canvas_accumulation}
\end{equation}
Here, $w^{v}_t$ multiplies nonnegative confidence, the garment mask $\mathbf{S}_t$, the view weight $\beta^{v}_t$, and the bilinear splatting weight.
Locations with zero total weight are set to zero, and a coverage channel indicates the supporting evidence.
Pixels outside the garment mask contribute no evidence.
The unposed normals are also averaged on finer canvases without learned confidences to preserve high-frequency detail.
This aggregation is independent of frame order and produces fixed-size canvases for any number of frames.
In practice, softplus maps $\ell_t$ to confidences, and a small positive constant stabilizes the denominator.

\paragraph{Placement and decoding.}
The canonical normal maps are expressed in a garment-specific framing.
A placement head reads both canvases through strided convolutions and global pooling and predicts the canonical garment center $\boldsymbol c$ and scale $s$.
The canvases are resampled into this framing and concatenated with the normal maps and masks of the canonical body rendered in the same framing.
A U-Net with self-attention at its coarser levels decodes these inputs into front and back canonical normal maps and mask scores in a single forward pass.

\subsection{Training the Fusion Network}
\label{sec:supp_fusion_training}

Tab.~\ref{tab:supp_training} summarizes the training configuration of all learned components.

\begin{table}[!htbp]
    \centering
    \caption{\textbf{Training configuration.} All components are trained on \defg{} with AdamW. The sparse-structure flow and geometry flow are adapted from TRELLIS.2~\cite{Xiang26} with rank-32 LoRA.}
    \label{tab:supp_training}
    \footnotesize
    \setlength{\tabcolsep}{2pt}
    \begin{tabular*}{\linewidth}{@{\extracolsep{\fill}}clrrr@{}}
        \toprule
        Stage & Component & Batch & \begin{tabular}[c]{@{}c@{}}Learning\\rate\end{tabular} & Updates \\
        \midrule
        \multirow{5}{*}[-4.75pt]{\rotatebox{90}{Canonical}} & Correspondence U-Net & 8 & $3\times10^{-4}$ & 40k \\
        & Fusion network & 48 & $1\times10^{-4}$ & 36.8k \\
        & \begin{tabular}[c]{@{}l@{}}Sparse geometry\\autoencoder\end{tabular} & 4 & $1\times10^{-6}$ & 7.4k \\
        & Sparse-structure flow & 16 & $1\times10^{-4}$ & 21.6k \\
        & Geometry flow & 8 & $1\times10^{-4}$ & 8.6k \\
        \midrule
        \multirow{2}{*}{\rotatebox{90}{Def.}} & Pixel-to-surface mapping & 256 & $3\times10^{-4}$ & 140k \\
        & Deformation flow & 32 & $5\times10^{-6}$ & 9.2k \\
        \bottomrule
    \end{tabular*}
\end{table}

Each training sample contains one garment from a \defg{} sequence and a random subset of $K$ frames.
We vary $K$ across training samples so the network learns to fuse both sparse and redundant observations.
We supervise the outputs with ground-truth canonical normal maps and masks, rendered from fixed front and rear viewpoints with the canonical body as an occluder, together with the canonical center and scale.
The correspondence U-Net is first trained with ground-truth pixel-to-canonical correspondences and then frozen.
The fusion loss is
\begin{equation}
\begin{aligned}
\mathcal{L}_{\mathrm{fusion}}={}&\mathcal{L}_{\mathrm{map}}+\mathcal{L}_{\mathrm{cos}}+\mathcal{L}_{\mathrm{mask}}\\
&+\mathcal{L}_{\mathrm{place}}+2\,\mathcal{L}_{\mathrm{hf}}.
\end{aligned}
\end{equation}
Here, $\mathcal{L}_{\mathrm{map}}$ is an $L_1$ loss between predicted and ground-truth front and back canonical normal maps, while $\mathcal{L}_{\mathrm{cos}}$ measures their cosine distance.
The term $\mathcal{L}_{\mathrm{mask}}$ supervises mask scores with an $L_1$ loss, and $\mathcal{L}_{\mathrm{place}}$ supervises the canonical center and log scale with a Smooth-$L_1$ loss.
The high-frequency term $\mathcal{L}_{\mathrm{hf}}$ uses an $L_1$ loss to match the residuals of the predicted and ground-truth normal maps after subtracting their Gaussian-smoothed versions.
To make the decoder robust to placement errors, the ground-truth framing used to read the canvases is randomly perturbed during training.

\subsection{Flow-Based Geometry Generation}
\label{sec:supp_shape_generation}

\paragraph{Conditioning.}
We encode each canonical normal map as a color image by mapping its unit normals to $(\mathbf{N}^{\mathrm{can}}+1)/2$ within the corresponding garment mask, with a black background.
A frozen DINOv3 ViT-L/16 encoder~\cite{Simeoni25} converts each image into tokens, which a trainable adapter normalizes and augments with a learned view embedding.
The front and back tokens are then concatenated into one conditioning sequence.
The sparse-structure flow and the geometry flow have separate adapters and view embeddings.

\paragraph{Geometry representation and training.}
We retain the O-Voxel pipeline of TRELLIS.2~\cite{Xiang26}.
The sparse-structure flow generates a coarse latent that a frozen decoder converts into the active cells $\Omega$.
The geometry flow generates latent features $\mathbf{Z}$ on these cells, and $\mathcal{D}_{\mathrm{geo}}$ decodes them into the canonical attributes (Eq.~\ref{eq:canonical_decoding}).
To adapt the sparse geometry autoencoder from generic objects to garments, we jointly fine-tune its encoder and decoder on canonical garments.
The encoder provides the latent targets for the geometry flow, while only the decoder is used at inference.
Both flows are initialized from the image-conditioned models of TRELLIS.2 and trained with
\begin{equation}
\mathcal{L}_{\mathrm{FM}}=\mathbb{E}_{\tau,\boldsymbol\epsilon}\Bigl[\bigl\|v_\theta(\mathbf{z}_\tau,\tau\mid\Phi)-(\mathbf{z}^\star-\boldsymbol\epsilon)\bigr\|_2^2\Bigr],
\end{equation}
where $\mathbf{z}_\tau=(1-\tau)\boldsymbol\epsilon+\tau\,\mathbf{z}^\star$, $\mathbf{z}^\star$ is the encoded ground-truth structure or geometry latent, $\boldsymbol\epsilon$ is Gaussian noise, $\tau$ the flow time, and $\Phi$ the conditioning tokens.
We adapt the transformer blocks with LoRA and train the input, output, and time-embedding layers, the adaptive normalization parameters, and the adapters.
Training uses ground-truth canonical normal maps and masks rendered with body occlusion, so the flows are trained independently of the fusion network.
At inference, the fused normal maps are encoded using their predicted masks.

\paragraph{Inference and mesh extraction.}
Each flow integrates 50 Euler steps from Gaussian noise, without classifier-free guidance.
We extract the canonical mesh $\mathbf{M}^{\mathrm{can}}$ from the decoded geometry (Fig.~\ref{fig:supp_canonical_walkthrough}(c)).
For two-piece outfits, the lower garment is kept inside the upper garment where the two overlap.
The canonical geometry, vertex identities, and connectivity remain fixed throughout the video, while posed vertex positions vary only through the displacement field $\mathbf{D}_t$.

\begin{figure*}[!t]
    \centering
    \includegraphics[width=\textwidth]{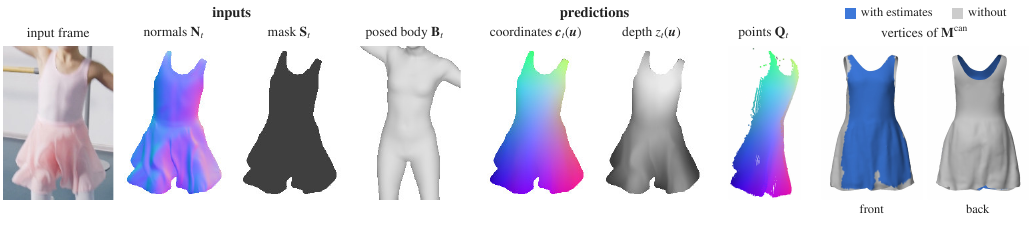}
    \caption{\textbf{Pixel-to-surface mapping on a real frame.}
    Conditioned on the observed garment normals and mask, the posed body, and the canonical mesh, the network predicts canonical coordinates and depth for visible garment pixels.
    Canonical coordinates are colored by their position in the canonical garment's bounding box.
    Right: the backprojected points $\mathbf{Q}_t$, shown from the side, and the vertices of $\mathbf{M}^{\mathrm{can}}$ supported by these partial displacement estimates.
    The estimates cover only visible garment regions, and the deformation flow predicts the motion of unobserved regions.}
    \label{fig:supp_mapping_walkthrough}
\end{figure*}

\section{Deformation Reconstruction: Details}
\label{sec:supp_deformation_reconstruction}

With $\mathbf{M}^{\mathrm{can}}$ fixed, pixel-to-surface mapping provides partial displacement estimates for each frame (Sec.~\ref{sec:supp_mapping}).
The deformation flow completes these estimates with inference-time guidance (Secs.~\ref{sec:supp_deformation_architecture}--\ref{sec:supp_guidance}).
We process frames in temporal order so that previous reconstructions can guide the current frame.
Each deformation flow starts from $\mathbf{D}_t(0)=\mathbf{0}$ and takes 50 Euler steps, as in Sec.~\ref{subsubsec:deformation_completion}.
Figs.~\ref{fig:supp_mapping_walkthrough} and~\ref{fig:supp_guided_trajectory} illustrate this process on a frame from the video in Fig.~\ref{fig:supp_canonical_walkthrough}.

\subsection{Pixel-to-Surface Mapping}
\label{sec:supp_mapping}

\paragraph{Inputs and architecture.}
The image-space inputs are the observed garment normals $\mathbf{N}_t$ and mask $\mathbf{S}_t$, renderings of the posed body $\mathbf{B}_t$ (normals, depth, and mask), and per-pixel viewing rays.
We also provide the camera parameters as a vector and encode the canonical mesh and body as geometric tokens.
Each token represents a point sampled on $\mathbf{M}^{\mathrm{can}}$ through its canonical position and normal, boundary flag, and position, offset, and orientation relative to the posed body.
The network jointly generates the canonical coordinate $\boldsymbol c_t(\boldsymbol u)$ and depth $z_t(\boldsymbol u)$ by flow matching.
Its velocity network is a five-level U-Net whose bottleneck attends to these tokens to condition the predictions on the canonical shape and body.

\paragraph{Training and inference.}
We train the network on \defg{} frames rendered from random cameras, using the ground-truth posed garment to compute targets in each view.
The loss combines flow matching on coordinates and depth with a consistency loss between the normals implied by the predicted depth and the ground-truth normals.
To match the inputs at inference, training uses ground-truth canonical meshes, remeshed copies, and meshes predicted by our shape branch.
At inference, we integrate 50 Euler steps from Gaussian noise.
Reusing the same noise sample throughout a video reduces stochastic variation between frames.

\paragraph{From pixels to displacement estimates.}
We slightly erode the observed garment mask $\mathbf{S}_t$ to discard unreliable boundary pixels, then retain only pixels inside the eroded mask.
For each valid pixel, we project its predicted canonical coordinate onto $\mathbf{M}^{\mathrm{can}}$ and backproject its predicted depth with the observed camera $\Pi_t$, following Sec.~\ref{subsubsec:pixel_surface_mapping}.
The resulting barycentric weights and 3D position contribute one row to $\mathbf{A}_t$ and $\mathbf{Q}_t$ in Eq.~\ref{eq:deformation_observations}.
The 3D positions are expressed in the coordinate system and scale of $\mathbf{V}^{\mathrm{can}}$.
The constraints cover only visible garment regions.
The deformation flow completes regions outside the camera's view or occluded by the body, which receive no displacement estimates (Fig.~\ref{fig:supp_mapping_walkthrough}, right).

\begin{figure*}[!t]
    \centering
    \includegraphics[width=\textwidth]{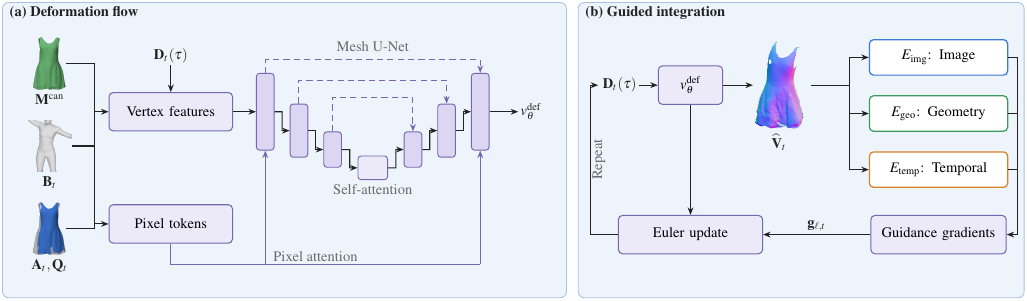}
    \caption{\textbf{Deformation flow and guided sampling.}
    (a)~A mesh U-Net predicts the velocity from vertex features that encode the current state, canonical geometry, posed body, and pooled partial displacement estimates. Pixel attention incorporates individual displacement estimates.
    (b)~At each guided Euler step, the guidance objectives are evaluated on the predicted endpoint. Their normalized and weighted gradients are subtracted from the flow update.}
    \label{fig:supp_deformation_network}
\end{figure*}

\subsection{Deformation Flow Network}
\label{sec:supp_deformation_architecture}

The velocity field $v_\theta^{\mathrm{def}}$ operates directly on the vertices of $\mathbf{M}^{\mathrm{can}}$ (Fig.~\ref{fig:supp_deformation_network}(a)).

\paragraph{Vertex features and pixel tokens.}
Besides the current displacement $\mathbf{D}_t(\tau)$, each vertex carries three groups of features.
Canonical features encode the vertex position, normal, boundary indicator, and area.
Body features encode the motion induced by the nearest canonical body points, together with the vertex's offset and distance to the posed body $\mathbf{B}_t$.
Constraint features summarize the mean, spread, and support of the partial displacement estimates on incident triangles (Eq.~\ref{eq:deformation_observations}).
Vertices without estimates receive zero constraint features.
Pooling loses the exact location of each estimate, so each vertex also attends to a few estimates from its incident triangles.
These pixel tokens encode the individual displacement estimates and their barycentric weights on the canonical mesh, as defined in Eq.~\ref{eq:deformation_observations}.

\paragraph{Mesh U-Net.}
We precompute a four-level hierarchy by progressively merging adjacent vertices of the canonical mesh.
At each level, residual blocks aggregate features over adjacent vertices and are modulated by the flow time.
The U-Net pools features to coarser levels and unpools them with skip connections.
Coarse self-attention connects distant parts of the garment, such as opposite sides of a skirt, while fine-level attention to pixel tokens introduces the individual estimates.
The network predicts the velocity of the full displacement field, not a residual relative to body-driven skinning.
The body serves only as a condition.

\subsection{Deformation Flow Training}
\label{sec:supp_deformation_training}

\paragraph{Training data.}
We train on \defg{} frames with partial displacement estimates computed online by the frozen mapping network.
This exposes the deformation flow to mapping errors during training.
To account for errors in the canonical meshes predicted from real videos, we use four mesh variants in equal proportions: the ground truth, a remeshed copy, and two samples from our shape branch, each reconstructed from only two frames.
For a canonical mesh that differs from the ground truth, we transfer the ground-truth motion to its vertices through dense correspondences and downweight vertices with ambiguous correspondences.

\paragraph{Objective.}
We train with flow matching along $\mathbf{D}_t^\tau=(1-\tau)\boldsymbol{\epsilon}+\tau\mathbf{D}_t^{\mathrm{gt}}$, where $\mathbf{D}_t^{\mathrm{gt}}$ is the (transferred) ground-truth displacement field, $\boldsymbol{\epsilon}$ is Gaussian noise, and $\tau\sim\mathcal{U}(0,1)$:
\begin{equation}
\begin{aligned}
\mathcal{L}_{\mathrm{def}}
={}&\mathbb{E}_{t,\tau,\boldsymbol{\epsilon}}\Bigl[
\bigl\|v_\theta^{\mathrm{def}}(\mathbf{D}_t^\tau,\tau\mid\mathbf{h}_t)\\
&\quad-(\mathbf{D}_t^{\mathrm{gt}}-\boldsymbol{\epsilon})\bigr\|_w^2\Bigr]
+\mathcal{L}_{\mathrm{roll}}.
\end{aligned}
\label{eq:deformation_training_loss}
\end{equation}
Here, $\|\cdot\|_w^2$ is the squared error weighted by vertex area and target reliability.
Rollout loss $\mathcal{L}_{\mathrm{roll}}$ integrates the flow from zero displacement~\cite{Wang26FE2E} over a few differentiable Euler steps, matching the inference initialization.
It compares the result with the target through point-to-surface, normal, edge-strain, and vertex losses to reduce the gap between training and integration.
We randomly drop all constraint features so that the network also handles missing evidence.

\subsection{Inference-Time Guidance}
\label{sec:supp_guidance}

\begin{figure*}[tp]
    \centering
    \includegraphics[width=\textwidth]{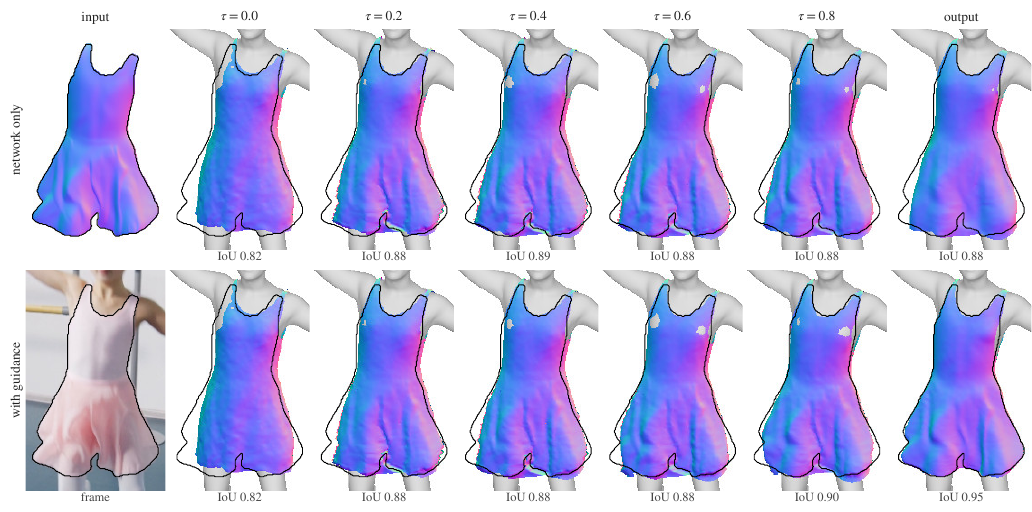}
    \caption{\textbf{Endpoint estimates during integration} for the frame of Fig.~\ref{fig:supp_mapping_walkthrough}.
    Each column shows the predicted endpoint $\widehat{\mathbf{V}}_t$ at flow time $\tau$, rendered as a normal map over the posed body (gray) in the observed view. The black curve marks the observed mask contour, and the numbers give the silhouette IoU.
    The top row uses the deformation flow alone, and the bottom row adds inference-time guidance.
    The deformation flow recovers the garment motion from partial displacement estimates, while guidance improves silhouette alignment and reduces visible body--garment intersections.}
    \label{fig:supp_guided_trajectory}
\end{figure*}

All guidance terms are evaluated on the predicted endpoint $\widehat{\mathbf{V}}_t$ of Eq.~\ref{eq:deformation_guidance_endpoint} and differentiated with respect to $\mathbf{D}_t(\tau)$ through the deformation network (Fig.~\ref{fig:supp_deformation_network}(b)).
Tab.~\ref{tab:supp_guidance_terms} lists all terms, and Fig.~\ref{fig:supp_guided_trajectory} shows their effect during integration.

\begin{table}[!htbp]
    \centering
    \caption{\textbf{Inference-time guidance terms.} $\eta_k$ is the step-size scale in millimeters at $\tau=1$ after gradient normalization. Normal guidance is activated after the coarse shape has formed.}
    \label{tab:supp_guidance_terms}
    \footnotesize
    \setlength{\tabcolsep}{3pt}
    \begin{tabular*}{\linewidth}{@{\extracolsep{\fill}}llcr@{}}
        \toprule
        Objective & Component & Active $\tau$ & $\eta_k$ \\
        \midrule
        $E_{\mathrm{img}}$ & silhouette $E_{\mathrm{sil}}$ & $[0,1]$ & 1.5 \\
        & normal $E_{\mathrm{nrm}}$ & $[0.5,1]$ & 3.0 \\
        \midrule
        $E_{\mathrm{geo}}$ & body penetration $E_{\mathrm{pen}}$ & $[0,1]$ & 1.5 \\
        & edge strain $E_{\mathrm{strain}}$ & $[0,1]$ & 1.0 \\
        & layer order $E_{\mathrm{layer}}$ (two-piece) & $[0,1]$ & 1.5 \\
        \midrule
        $E_{\mathrm{temp}}$ & acceleration $E_{\mathrm{acc}}$ & $[0,1]$ & 1.0 \\
        & hidden acceleration $E_{\mathrm{hacc}}$ & $[0,1]$ & 2.0 \\
        \bottomrule
    \end{tabular*}
\end{table}

\paragraph{Image alignment.}
$E_{\mathrm{img}}=E_{\mathrm{sil}}+E_{\mathrm{nrm}}$ compares the rendered endpoint with the observed silhouette and normals, accounting for occlusion by the body and other garments.
The silhouette term matches the projected midpoints $\widehat{\mathcal{C}}_t$ of the visible silhouette edges of $\widehat{\mathbf{V}}_t$ with the contour pixels $\mathcal{C}_t$ of $\mathbf{S}_t$:
\begin{equation}
\begin{aligned}
E_{\mathrm{sil}}={}&\tfrac{1}{2}\operatorname*{mean}_{\boldsymbol x\in\widehat{\mathcal{C}}_t}\rho\bigl(d(\boldsymbol x,\mathcal{C}_t)\bigr)\\
&+\tfrac{1}{2}\operatorname*{mean}_{\boldsymbol y\in\mathcal{C}_t}\rho\bigl(d(\boldsymbol y,\widehat{\mathcal{C}}_t)\bigr),
\end{aligned}
\label{eq:supp_silhouette}
\end{equation}
where $d(\cdot,\mathcal{C})$ is the distance to the closest element of $\mathcal{C}$ and $\rho$ the Huber penalty.
We exclude contour pixels next to garment regions hidden behind the body because they mark an occlusion boundary rather than the garment's extent.
As the edge midpoints move with the vertices, this term provides gradients even when the silhouettes do not overlap.
The normal term compares rendered and observed normals on the pixels $\mathcal{U}_t$ covered by both:
\begin{equation}
\begin{aligned}
E_{\mathrm{nrm}}&=\operatorname*{mean}_{\boldsymbol u\in\mathcal{U}_t}\kappa\tanh\!\left(\frac{1-\langle\hat{\boldsymbol n}_t(\boldsymbol u),\mathbf{N}_t(\boldsymbol u)\rangle}{\kappa}\right),\\
\hat{\boldsymbol n}_t(\boldsymbol u)&=\mathcal{R}_{N}(\widehat{\mathbf{V}}_t,F)(\boldsymbol u).
\end{aligned}
\label{eq:supp_normal}
\end{equation}
Here, $\kappa>0$ controls saturation.
For small deviations, the penalty behaves like cosine distance. Saturation limits the influence of normals that the surface cannot match, such as erroneous estimates.
We activate $E_{\mathrm{nrm}}$ in the second half of integration, once the coarse shape has formed and normal alignment becomes informative.

\paragraph{Geometric plausibility.}
$E_{\mathrm{geo}}$ discourages body penetration, excessive stretching, and incorrect layer ordering, including where the image provides no constraint.
With $\operatorname{sd}(\cdot)$ the signed distance to $\mathbf{B}_t$ (negative inside) and $[\cdot]_+=\max(\cdot,0)$,
\begin{equation}
\begin{aligned}
E_{\mathrm{pen}}&=\operatorname*{mean}_{i}\,\bigl[m-\operatorname{sd}(\hat{\boldsymbol v}_{i,t})\bigr]_+^2,\\
E_{\mathrm{strain}}&=\operatorname*{mean}_{(i,j)}\bigl[\ell_{ij}-\lambda\,\ell^{\mathrm{can}}_{ij}\bigr]_+^2,
\end{aligned}
\label{eq:supp_geometric}
\end{equation}
where $m$ is a safety margin of 2\,mm, $\ell_{ij}$ and $\ell^{\mathrm{can}}_{ij}$ are the lengths of edge $(i,j)$ in $\widehat{\mathbf{V}}_t$ and $\mathbf{V}^{\mathrm{can}}$, and $\lambda>1$ is a stretch threshold calibrated per garment category.
For two-piece outfits, $E_{\mathrm{layer}}$ penalizes upper-garment vertices whose signed distance to the lower garment falls below $m$ in overlapping regions.
The same hinge penalty keeps the upper garment outside the lower one.
\paragraph{Temporal coherence.}
We use the estimated body motion to transport the reconstructions $\mathbf{V}_{t-1}$ and $\mathbf{V}_{t-2}$ from the two preceding frames to frame $t$.
Each vertex retains its offset relative to its nearest body points and follows their local rigid motion.
The transported references $\mathbf{V}^{\to t}_{t-1}$ and $\mathbf{V}^{\to t}_{t-2}$ factor out body-driven motion, so the temporal terms regularize garment motion relative to the body:
\begin{equation}
\begin{aligned}
E_{\mathrm{acc}}&=\operatorname*{mean}_{i}\|\boldsymbol\alpha_{i,t}\|_2^2,\quad
E_{\mathrm{hacc}}=\frac{\sum_i\mu_{i,t}\|\boldsymbol\alpha_{i,t}\|_2^2}{\max(1,\sum_i\mu_{i,t})},\\
\boldsymbol\alpha_{i,t}&=\hat{\boldsymbol v}_{i,t}-2\,\boldsymbol v^{\to t}_{i,t-1}+\boldsymbol v^{\to t}_{i,t-2},
\end{aligned}
\label{eq:supp_temporal}
\end{equation}
where $\mu_{i,t}\in\{0,1\}$ marks vertices hidden in the observed view.
For a fixed frame interval, the transported second difference $\boldsymbol\alpha_{i,t}$ is proportional to acceleration.
The hidden-region term strengthens regularization where image evidence is weak.

\begin{figure*}[!t]
    \centering
    \includegraphics[width=0.94\textwidth]{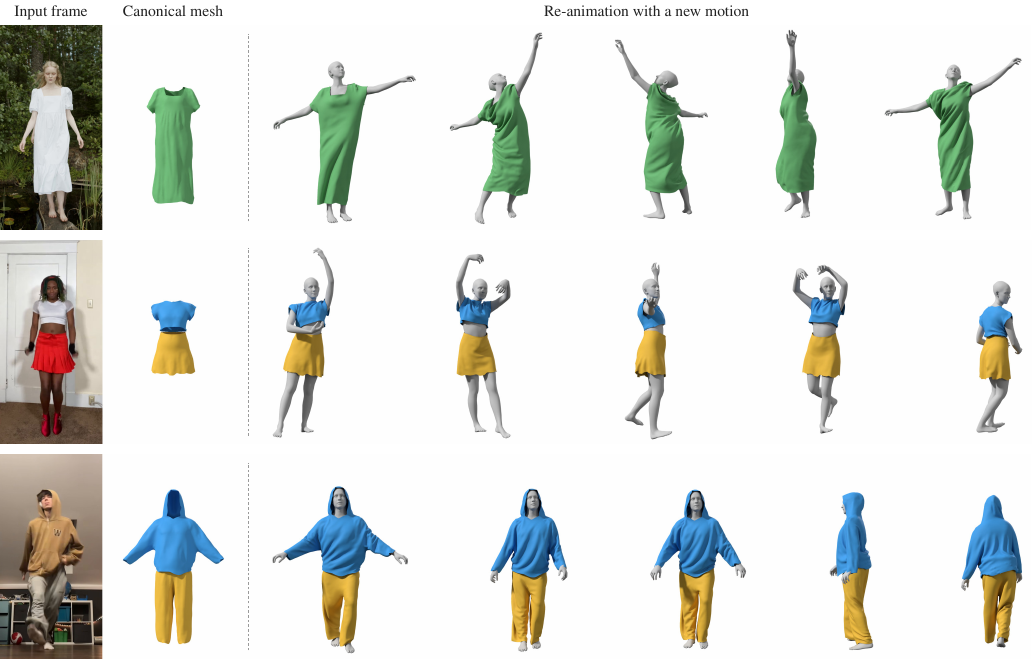}
    \caption{\textbf{Re-animating reconstructed garments.}
    Each row shows an input frame, the reconstructed canonical garments without the body, and their simulation on the estimated body under a new AMASS motion: dance turns (top), flamenco (middle), and a moonwalk (bottom).
    The reconstructions retain their garment structure under the new motions.}
    \label{fig:supp_app_reanimation}
\end{figure*}

\paragraph{Guidance operator.}
For each term $E_k$ of objective $E_\ell$, let $\nabla E_k=\nabla_{\mathbf{D}_t(\tau)}E_k(\widehat{\mathbf{V}}_t)$, computed by backpropagation through the extrapolated endpoint and the network.
Since the terms differ in units and magnitude, we apply a normalization operator $\mathcal{N}$ before combining their gradients:
\begin{equation}
\mathbf{g}_{\ell,t}=\tau\sum_{k\in\mathcal{I}_\ell}\eta_k\,\mathcal{N}\!\left(\nabla E_k\right).
\label{eq:supp_guidance_computation}
\end{equation}
Here, $\mathcal{I}_\ell$ indexes the terms of $E_\ell$ active at flow time $\tau$, following Tab.~\ref{tab:supp_guidance_terms}.
The operator $\mathcal{N}$ normalizes gradient scales and bounds per-vertex magnitudes, making $\eta_k$ interpretable as a step-size scale in millimeters.
This defines the operator $\mathcal{G}_\ell$ in Eq.~\ref{eq:deformation_guidance_gradient}.
The factor $\tau$ increases the guidance strength as the endpoint estimate becomes more reliable.
In our implementation, $\mathcal{N}$ divides each gradient by the 99th percentile of its per-vertex norms plus a small positive constant to avoid division by zero, then limits each resulting per-vertex norm to 2.

\paragraph{Guided integration.}
At each Euler step, we subtract the image, geometric, and temporal updates from the flow update, following Eq.~\ref{eq:deformation_guided_update}.
The final displacement field reconstructs the frame as $\mathbf{M}_t=(\mathbf{V}^{\mathrm{can}}+\mathbf{D}_t(1),F)$.
Network weights and canonical connectivity remain fixed throughout inference.

\section{Downstream Applications}
\label{sec:supp_applications}

\begin{figure*}[!t]
    \centering
    \includegraphics[width=\textwidth]{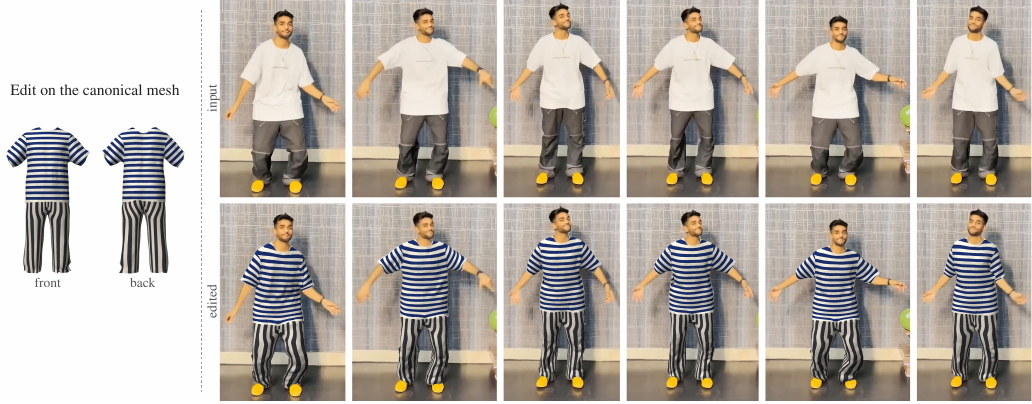}
    \caption{\textbf{Texture editing with persistent surface correspondence.}
    Stripes are defined once on the canonical garments, shown on the left from front and back, and transferred to the reconstructed sequence on the right. Input frames appear above their edited counterparts.
    The pattern follows the shirt and trousers as the pose and folds change, while foreground arms and hands remain visible.}
    \label{fig:supp_app_texture}
\end{figure*}

The canonical mesh and persistent vertex identities of \defo{} allow reconstructed garments to be edited and animated under new motions.
We demonstrate re-animation and texture editing on real-video reconstructions in Figs.~\ref{fig:supp_app_reanimation} and~\ref{fig:supp_app_texture}.

\subsection{Re-animation}
\label{sec:supp_reanimation}

The canonical mesh provides a draped garment configuration from which a cloth simulator can generate new motion.
We simulate reconstructed garments on the body estimated from the input video using ContourCraft~\cite{Grigorev24} with its released weights and a common set of material parameters.
The body transitions from the canonical A-pose to a new AMASS~\cite{Mahmood19} motion, and garments in an outfit are simulated jointly with support regions pinned to the body.

The meshes require no remeshing or manual repair.
For two-piece outfits, a small automatic offset separates overlapping layers before simulation, and a final collision pass restores body clearance.
Fig.~\ref{fig:supp_app_reanimation} shows the resulting garments under new dance motions.

\subsection{Texture Editing}
\label{sec:supp_texture}

We define a texture pattern once on the canonical surface and transfer it to every reconstructed frame through persistent vertex correspondence.
The pattern follows garment motion and folds without per-frame matching (Fig.~\ref{fig:supp_app_texture}).
During compositing, the estimated body accounts for occlusion, preserving the appearance of foreground arms and hands.

\section{Limitation and Future Work}
\label{sec:supp_limitations}

Our method reconstructs garment geometry and motion without explicitly estimating the physical properties of each garment, such as bending and stretching stiffness.
The re-animation results in Sec.~\ref{sec:supp_reanimation} use a common set of material parameters, so the simulated response under new motions may differ from that of the original fabric.
Future work could jointly estimate geometry, motion, and material properties from video to support re-animation that better reflects each garment's physical behavior.

\end{document}